\documentclass[11pt,letterpaper]{article}
\usepackage[T1]{fontenc}
\usepackage[utf8]{inputenc}
\usepackage{lmodern,microtype}
\usepackage[textwidth=6.5in,textheight=9.08in,headheight=15pt,headsep=16pt,footskip=28pt]{geometry}
\usepackage{amsmath,amssymb,booktabs,array,tabularx,caption,placeins}
\usepackage{tikz,titlesec,fancyhdr}
\usepackage[round,authoryear]{natbib}
\usepackage{xurl,hyperref}
\input{glyphtounicode.tex}
\definecolor{ink}{HTML}{182D3C}
\definecolor{accent}{HTML}{006663}
\definecolor{rulegray}{HTML}{B7C7CA}
\definecolor{tint}{HTML}{EDF4F3}
\newcommand{\Title}{Do Better Answers Make Better Learners?}
\newcommand{\Subtitle}{Testing a Path to Recursive Self-Improvement in Language Models}
\title{\Title\space\Subtitle}
\author{Lilian Xu \and Bertrand Hassani}
\hypersetup{unicode=true,colorlinks,linkcolor=accent,citecolor=accent,urlcolor=accent,
bookmarksnumbered=true,bookmarksopen=false,pdftitle={\Title\space\Subtitle},
pdfauthor={Lilian Xu, Bertrand Hassani},
pdfsubject={Lilian Xu (corresponding author, lilian.xu@quant.global), Quant AI Lab, Paris, France. Bertrand Hassani (bertrand.hassani@quant.global), QUANT AI Lab, C. de Arturo Soria, 122, 28043 Madrid, Spain. Department of Computer Science, University College London, Gower Street, London WC1E 6EA, UK. Centre d’Économie de la Sorbonne (CES), Maison des Sciences Économiques (MSE), Université Paris 1 Panthéon-Sorbonne, 106-112 Boulevard de l’Hôpital, 75013 Paris, France. Institut Louis Bachelier, Palais Brongniart, 28 Place de la Bourse, 75002 Paris, France.},
pdfkeywords={recursive self-improvement, language models, self-training, transfer, continual learning}}
\titleformat{\section}{\Large\bfseries\sffamily\color{ink}}{\thesection}{.65em}{}
\titleformat{\subsection}{\large\bfseries\sffamily\color{ink}}{\thesubsection}{.65em}{}
\titlespacing*{\section}{0pt}{16pt plus 3pt minus 3pt}{6pt}
\titlespacing*{\subsection}{0pt}{11pt plus 2pt minus 2pt}{4pt}
\newcommand{\headingroom}[1]{\par\ifdim\pagegoal<\dimexpr\pagetotal+#1\relax\newpage\fi}
\AddToHook{cmd/section/before}{\headingroom{105pt}}
\makeatletter
\AddToHook{cmd/subsection/before}{\if@nobreak\else\headingroom{74pt}\fi}
\makeatother
\newcommand{\topic}[1]{\par\medskip\noindent\textbf{#1}\enspace\ignorespaces}

\tikzset{plot/.style={x=1pt,y=-1pt,every node/.style={inner sep=0pt,outer sep=0pt,font=\small\sffamily,text=ink},line width=.8pt},
 gridline/.style={draw=rulegray,line width=.4pt},guide/.style={draw=ink,line width=.7pt}}
\begin{document}
\thispagestyle{plain}
\pdfbookmark[0]{\Title\space\Subtitle}{title}
\begin{center}
{\sffamily\bfseries\color{ink}\fontsize{21}{25}\selectfont\Title\par}
\vspace{2pt}
{\large\bfseries\color{ink}\Subtitle\par}
\vspace{7pt}
{\large
\renewcommand{\thefootnote}{*}%
Lilian Xu\textsuperscript{1}\footnote[1]{Corresponding author: Lilian Xu}\quad and\quad Bertrand Hassani\textsuperscript{2,3,4,5}\par}
\vspace{2pt}
{\fontsize{9}{10.5}\selectfont
\textsuperscript{1}\thinspace Quant AI Lab, Paris, France\\
\textsuperscript{2}\thinspace QUANT AI Lab, C. de Arturo Soria, 122, 28043 Madrid, Spain\\
\textsuperscript{3}\thinspace Department of Computer Science, University College London, Gower Street, London WC1E 6EA, UK\\
\textsuperscript{4}\thinspace Centre d’Économie de la Sorbonne (CES), Maison des Sciences Économiques (MSE),\\
Université Paris 1 Panthéon-Sorbonne, 106-112 Boulevard de l’Hôpital, 75013 Paris, France\\
\textsuperscript{5}\thinspace Institut Louis Bachelier, Palais Brongniart, 28 Place de la Bourse, 75002 Paris, France\par}
\vspace{1pt}
{\small
\href{mailto:lilian.xu@quant.global}{\texttt{lilian.xu@quant.global}}\qquad
\href{mailto:bertrand.hassani@quant.global}{\texttt{bertrand.hassani@quant.global}}\par}
\end{center}
\begin{center}\small\sffamily\bfseries Abstract\end{center}
{\small\noindent When a language model studies its own answers, which gains carry forward? We tested a path to recursive self-improvement in synthetic worlds where we could check every premise. We compared studying selected conclusions (consolidation) with rehearsing facts for the same number of updates. On taught questions the models had solved correctly in two pre-update passes, consolidation raised direct accuracy on new wordings by 88.52 percentage points in Qwen3-0.6B-Base and 79.47 in OLMo-2-0425-1B. Gains on previously solved questions outside the teaching list were 3.57 and 3.44 points. Step-by-step reconstruction trailed rehearsal on the taught subset, although Qwen improved by 12.66 points over its factual starting checkpoint on the full panel. In a separate Qwen3-4B-Base experiment, seven of twelve planned worlds qualified. Practicing a true fact about a person could interfere with answering about their mentor. A false admission required the same wrong answer in at least six of eight attempts. The increase over matched practice was 17.64 points greater when the model generated a premise directly than when it reconstructed it from elementary facts. In 244 of 252 such errors under direct generation and competing practice, none of the eight attempts ended correctly. Correcting teaching labels helped smaller models answer dependent questions through direct reuse. After one round, consolidation and rehearsal first reached 90\% recall on a common new lesson at the same recorded step in every pair. With checks every ten updates and final recall near ceiling, we found no clear evidence that better answers led to faster learning.
\par}
\section{Introduction}\label{sec:opening}
A language model solves a problem in two steps, writes down its answer and trains on what it wrote. The next time, it answers in one step. Has it gained a fact it can use to teach itself something else? Will it learn the next fact any faster?

An answer can matter again before the next update. Suppose Nela's mentor Ivo works for Rowan. Nela works for Linden. Asked where her mentor's employer is based, the model can name Rowan directly or identify Ivo first. If it supplies Linden instead, even a flawless directory returns the wrong city whenever the firms have different headquarters. If several attempts agree on that city, the model may select its own mistake as a training example.

We study a route to recursive self-improvement (RSI) through self-generated supervision. A better curriculum alone could sustain gains with a fixed learning algorithm. Greater responsiveness to instruction offers another route. Faster learning on a common lesson is one test of the recipient, neither a definition of RSI nor a requirement for it. We keep the algorithm fixed and test links in a proposed cycle. Autonomous RSI remains untested.

Self-training can concentrate probability on answers already within reach \citep{snell,huang}. This can make an answer easier to elicit without establishing its value as a lesson. Task success also need not make an agent a better editor of another agent~\mbox{\citep{surina}}.\par
We follow individual questions across training policies, then ask what happens when an answer becomes a premise and a candidate for another lesson. In separate comparisons, we test the value of corrected labels and how quickly different recipients learn the same facts (Figure~\ref{fig:story}).

\noindent\begin{minipage}{\linewidth}
\captionsetup{type=figure,skip=7pt}
\centering
\begin{minipage}{.94\linewidth}
\centering
\includegraphics[width=\linewidth]{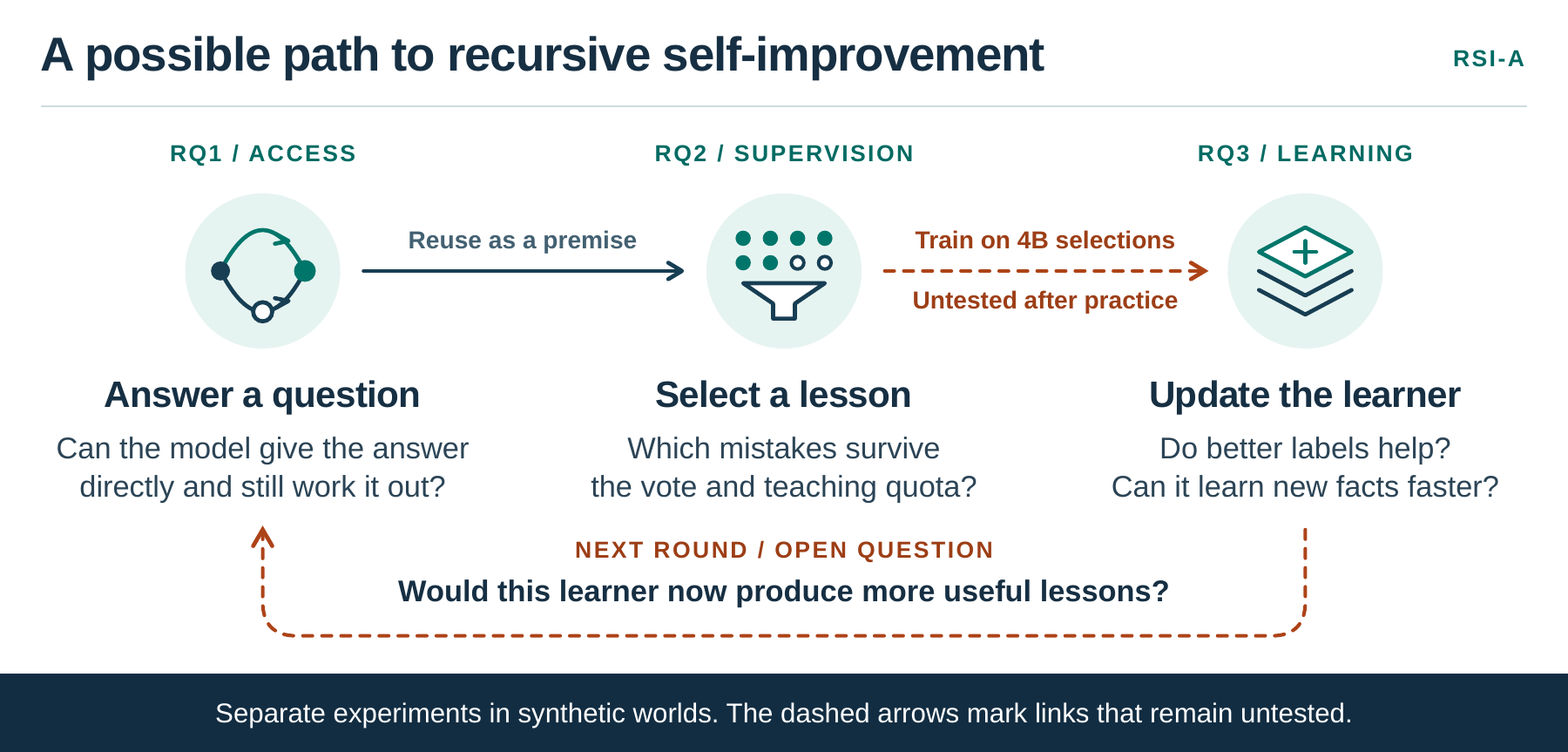}\par
\vspace{4pt}%
\includegraphics[width=\linewidth]{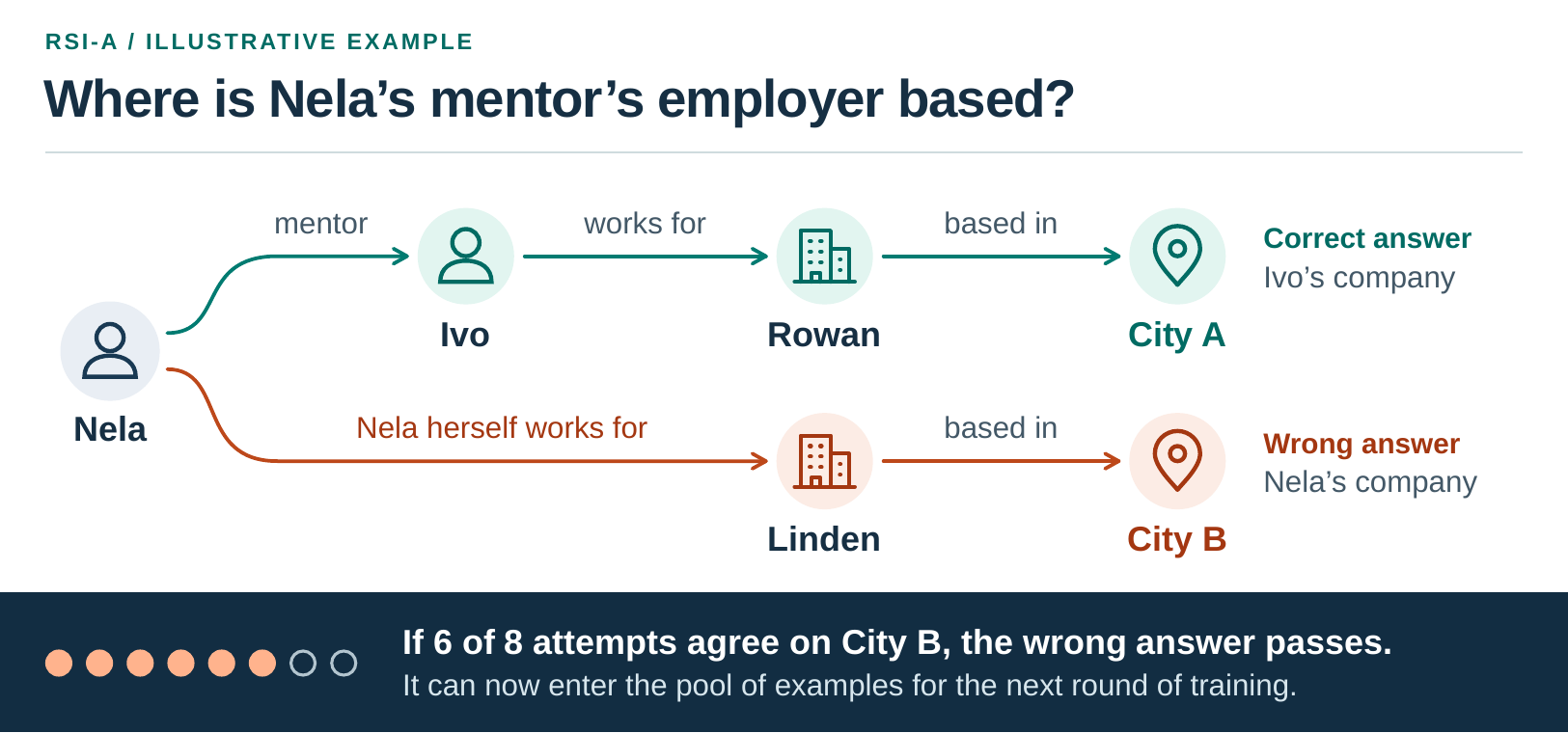}%
\end{minipage}
\caption{\textbf{How could one round of self-training improve the next?} In the RQ2 example, City B passes the vote. A teaching quota can still exclude it. RQ3 did not train recipients on the post-practice 4B selections from RQ2 or test whether they would produce better lessons in turn.}\label{fig:story}
\end{minipage}\par

\begingroup
\setlength{\medskipamount}{5pt plus 1pt minus 1pt}
\topic{RQ1. What becomes easier after self-training?}
We ask for previously derived conclusions in new words, test their reconstruction and then withhold entire combinations of facts in a separate experiment.

\topic{RQ2. When an answer becomes a premise, how reliable is the resulting supervision?}
We vary how models obtain a premise and which truths they practice. We ask which errors win a vote and which would survive a teaching quota.

\topic{RQ3. What does a recipient gain from better labels, and how readily does it learn a common new lesson?}
We change labels at a common starting point. Separately, we give the same new facts to learners with different training histories.\par
\endgroup
\FloatBarrier
\section{How to separate a teaching effect from a learner effect}\label{sec:design}
\begingroup
\setlength{\baselineskip}{12.8pt}
\setlength{\intextsep}{7pt plus 1pt minus 1pt}
\setlength{\abovedisplayskip}{5pt plus 2pt minus 1pt}
\setlength{\belowdisplayskip}{5pt plus 2pt minus 1pt}
\titlespacing*{\subsection}{0pt}{8pt}{4pt}
\subsection{Worlds, questions and outcomes}
We trained base language models on fictional people, organizations and places. We recorded mentorship, birthplace, employment, headquarters and country relations, so we could score every step (Table~\ref{tab:glossary}). Two firms can share a city, so an incorrect employer can still lead to a correct ending.

\begin{table}[htbp]\centering
\caption{\textbf{Terms and units.} Each request has one target. Multiple attempts on that request share the model and the world.}\label{tab:glossary}
\small\renewcommand{\arraystretch}{1.04}
\begin{tabularx}{\linewidth}{@{}>{\raggedright\arraybackslash}p{.26\linewidth}X@{}}
\toprule
Term & Meaning in the experiments\\
\midrule
Synthetic world, graph & A synthetic world is a fictional population with fixed facts. Its graph represents entities as nodes and facts as labeled edges.\\
Training history,\newline starting checkpoint & A training history traces a learner's updates in one world. Paired branches share a model state, the starting checkpoint.\\
Key, wording, request & A subject and relation identify a key. A wording realizes a question. A request is the evaluation unit on which an outcome is scored.\\
Rehearsal,\newline Consolidation & Rehearsal practices elementary facts. Consolidation reallocates part of that budget to selected conclusions.\\
Direct access,\newline chain reconstruction & Direct access asks for a conclusion in one response. Chain reconstruction asks for each elementary answer in turn and scores the ending.\\
Regeneration (R) & The model answers directly to obtain a composite premise, then passes that name to a further question.\\
Atomic reconstruction (A) & The model answers elementary questions in order, passing each resolved name forward. Neither R nor A normally reads a saved answer.\\
Vote and admission & A vote counts matching answers. The threshold determines admission. The outcome is a correct admission ($C$), false admission ($F$) or abstention ($X$).\\
Selection and\newline training exposure & A teaching quota limits how many admitted answers are selected. Exposure counts presentations to the recipient (the learner trained on them).\\
\bottomrule
\end{tabularx}
\end{table}

We used base models from the Qwen3 and OLMo 2 families \citep{qwen,olmo}. For Qwen3-0.6B-Base and OLMo-2-0425-1B (hereafter Qwen and OLMo), the main tests used greedy decoding. The separate Qwen3-4B-Base experiments usually required six of eight attempts to agree. A stopped attempt used up one chance.

Coverage is the fraction of eligible requests with an admission. Precision is the fraction of admissions that are correct. When coverage is zero, precision is undefined. Appendix~\ref{sec:framework} gives the formal definitions.

\subsection{Which comparison is missing from self-training?}
Let $Y_{ij}$ be a score after recipient $i$ trains on material $j$ at a fixed budget. Suppose 0 and 1 index earlier and later versions of a system. A comparison of the two models each taught by itself observes only $Y_{00}$ and $Y_{11}$. Even a large increase leaves two quantities unknown.
\begin{equation}
Y_{11}-Y_{00}
=\underbrace{(Y_{01}-Y_{00})}_{\text{change the material}}
+\underbrace{(Y_{11}-Y_{01})}_{\text{change the recipient}} .
\label{eq:diagonal}
\end{equation}
The first term needs the earlier recipient trained on the later material. To ask whether the value of the material depends on who studies it, we also need the opposite pairing. The interaction is
\begin{equation}
 K=(Y_{11}-Y_{10})-(Y_{01}-Y_{00}).
 \label{eq:compat}
\end{equation}
We changed generated labels at a common start in one experiment and gave different recipients a common lesson in another. Each comparison answers part of the question. Their outcomes cannot fill the missing cells for a single cycle.

\par\endgroup
\headingroom{95pt}
\subsection{Pairing and uncertainty}
We paired branches from a common checkpoint in each world. Let $\Delta_{gr}$ be the policy difference in percentage points (pp) for procedure $r$ in world $g$. Across $W$ worlds the interaction is
\begin{equation}
 I=\frac{1}{W}\sum_{g=1}^W(\Delta_{gR}-\Delta_{gA}).
 \label{eq:common}
\end{equation}
For two-step questions, we compare direct access with chain reconstruction. A positive $I$ means a larger increase or smaller decrease under direct generation. This favors it for correct answers and counts against it for errors, irrespective of the final levels.

Brackets give two-sided 95\% paired Student intervals unless indicated. We took differences within histories, then weighted histories equally. Pooling requests gives more weight to larger samples. Rounding after calculation can leave a 0.01 discrepancy. Intervals assume approximately independent, representative histories conditional on shared starting models and screening, with reasonably regular paired differences. With only three OLMo graphs, individual effects are more informative than interval endpoints. We leave linear intervals untruncated. A single accuracy change is bounded by $\pm100$ pp, a difference of changes by $\pm200$ pp. Repeated measures and secondary comparisons are descriptive, without multiplicity adjustment.

We used experimental outcomes through 24 December 2026 at 08:01:40 UTC. Appendix~\ref{sec:scope} distinguishes dated internal plans from retrospective analyses, including our subsequent pairing of answers by key.
\FloatBarrier
\section{Studying a conclusion makes it easier to give directly}\label{sec:access}

\subsection{A new wording of a previously solved question}
Could the model already derive the answer it was about to study? For each of ten Qwen graphs and three OLMo graphs, we used two greedy passes at the first factual checkpoint. The first attempted all 1,598 two-step questions. The second processed the ordered pool in blocks and selected the first 800 completed chains, including errors. Batching can change outputs even at the same weights. We required the intermediate and final answers to be correct in both passes and the key to be selected. To observe both ways of answering after training, we intersected this set with a fixed random panel of 500 keys per graph. No later success entered the restriction.

The resulting 1,416 Qwen and 601 OLMo keys define our main retrospective comparison. The families share graphs 10--12. Within each family and graph, we compared two allocations of 500 updates of 32 records. Factual rehearsal used 15,840 uniformly sampled factual records and 160 general examples. Consolidation used 8,000 presentations of selected conclusions, 3,920 targeted and 3,920 uniform factual records, and 160 general examples. Factual practice thus differed in amount and focus. Order, context, tokens and computation could differ too. We compared policies at equal steps without randomizing individual conclusions.

\begin{table}[!ht]\centering
\caption{\textbf{The same taught keys under both policies.} Graph-mean accuracy (\%) after round one. Direct trials count two held-out wordings per key, chains one greedy ending. Differences are consolidation minus factual rehearsal in pp with paired 95\% intervals over 10 Qwen and 3 OLMo graphs. The interaction subtracts the chain change from the direct change.}\label{tab:access}
\begingroup\small\setlength{\tabcolsep}{4.6pt}\renewcommand{\arraystretch}{1.15}%
\begin{tabular}{@{}llrrrr@{}}
\toprule
Model & Test & Trials & Rehearsal & Consolidation & Difference [95\% interval] \\
\midrule
Qwen & Direct & 2,832 & 0.30 & 88.81 & $88.52\;[81.72, 95.31]$ \\
 & Chain & 1,416 & 96.62 & 81.68 & $-14.94\;[-16.70, -13.18]$ \\
 & Interaction &  &  &  & $103.46\;[95.63, 111.28]$ \\
\addlinespace
OLMo & Direct & 1,202 & 0.09 & 79.56 & $79.47\;[49.12, 109.83]$ \\
 & Chain & 601 & 95.32 & 86.72 & $-8.60\;[-13.69, -3.50]$ \\
 & Interaction &  &  &  & $88.07\;[55.44, 120.69]$ \\
\bottomrule
\end{tabular}
\endgroup\space
\end{table}

\begin{figure}[!ht]\centering
\includegraphics[width=.975\linewidth]{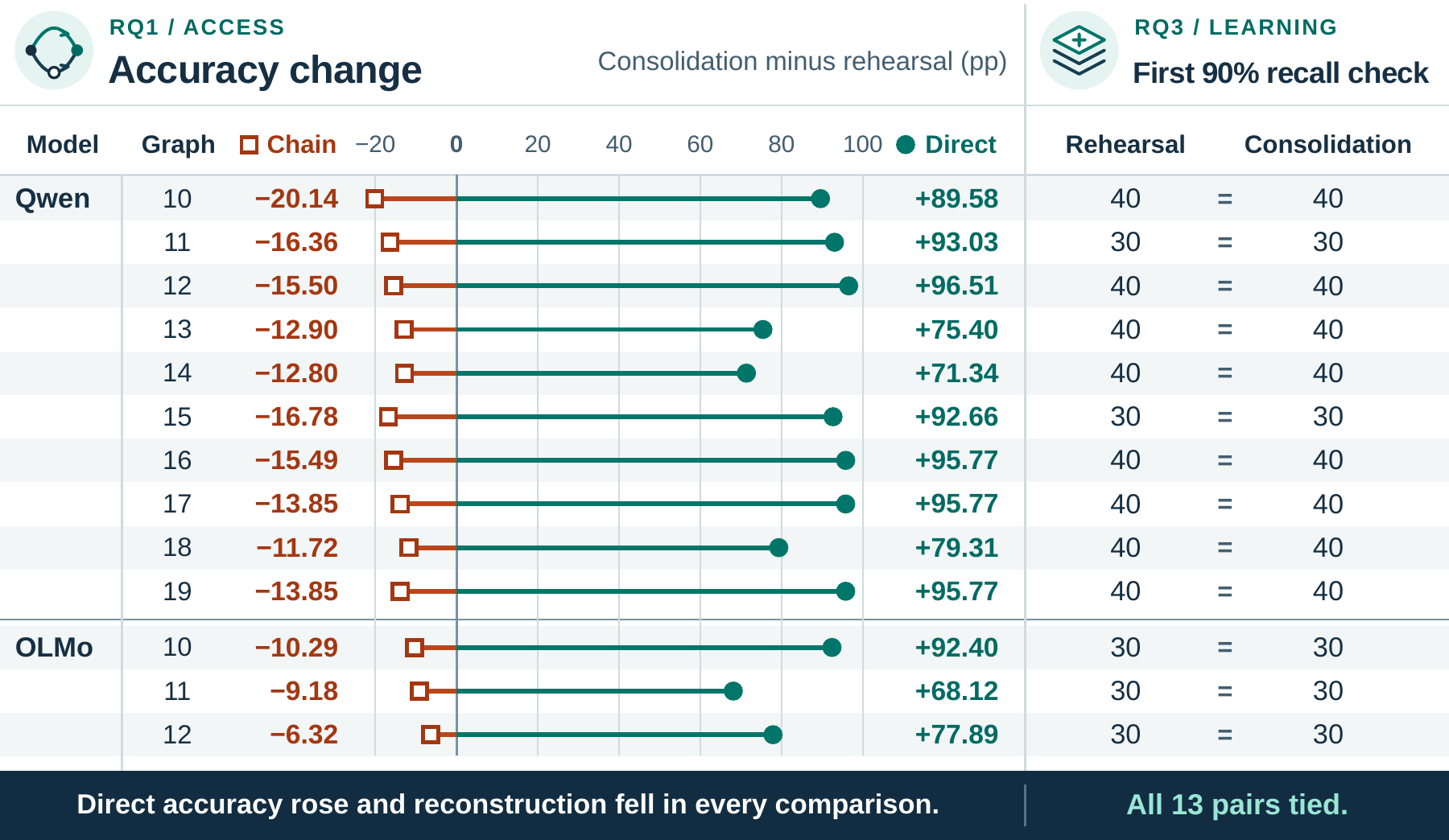}
\caption{\textbf{Two tests of the same first-round histories.} Left, the change in accuracy on taught questions solved twice before training. Squares show greedy chain endings and circles show results across two direct wordings. Right, copies learned 200 new facts. Entries give the first update at which a check recorded at least 180 correct. We checked every ten updates, so the ties cannot resolve differences between checks. The two models share graphs 10--12.}\label{fig:access}
\end{figure}

On 2,832 held-out forms, Qwen gave 2,509 correct direct answers under consolidation versus 9 under rehearsal. On 1,202 forms, OLMo gave 956 under consolidation versus 1 under rehearsal. The graph-mean gains were 88.52 and 79.47~pp (Table~\ref{tab:access}). On OLMo graphs 10, 11 and 12, the gains were 92.40, 68.12 and 77.89~pp (Figure~\ref{fig:access}).

Among questions solved on the initial pass but absent from the teaching list, consolidation led rehearsal by 3.57 pp [2.80, 4.33] in Qwen and 3.44 pp [1.43, 5.46] in OLMo. This group required only one correct ending. Memorization could contribute to the larger gains on taught keys, but difficulty and pool position also differ.

\headingroom{98pt}
\subsection{Can the model still reconstruct an answer it gives directly?}
Consolidation yielded 1,157 correct chain endings versus 1,369 under rehearsal in Qwen and 521 versus 573 in OLMo. Incomplete chains failed. A correct ending counted even after an incorrect intermediate answer. Reconstruction trailed rehearsal by 14.94 and 8.60 pp, respectively. The direct gain and reconstruction deficit appeared in every graph (Figure~\ref{fig:access}). Their separation ($+103.46$ and $+88.07$ pp) compares \emph{policy effects}. Within consolidation, direct accuracy exceeded reconstruction by 7.13 pp in Qwen and trailed it by 7.16 pp in OLMo. Both intervals included zero.

\begin{table}[htbp]\centering
\caption{\textbf{Chain outcomes on questions with a direct gain.} A gain means more correct direct wordings under Consolidation. The last four columns partition the gains. The percentages divide losses by all gains, pooling keys within each model.}\label{tab:gains}
\small\renewcommand{\arraystretch}{1.13}
\begin{tabular*}{\linewidth}{@{\extracolsep{\fill}}lrrrrrr@{}}
\toprule
& & & \multicolumn{4}{c}{Correct chain ending among direct gains}\\
\cmidrule(l){4-7}
Model & Eligible & Gains & Both & Rehearsal only & Consolidation only & Neither\\
\midrule
Qwen & 1,416 & 1,348 & 1,073 & 230 (17.1\%) & 32 & 13\\
OLMo & 601 & 585 & 489 & 68 (11.6\%) & 19 & 9\\
\bottomrule
\end{tabular*}
\end{table}

\topic{Did the gains and losses occur on the same questions?}
We paired questions retrospectively across policies. We call a correct ending under rehearsal and an incorrect one under consolidation a reconstruction loss. Among direct gains, both policies gave the correct chain ending in 79.6\% of Qwen cases and 83.6\% of OLMo cases. Yet on 230 and 68 questions, respectively, only rehearsal did (Table~\ref{tab:gains}). Both patterns occurred in every graph.

Direct gains covered 95.2\% and 97.3\% of eligible keys. How much overlap would those high rates alone predict? Uniformly shuffling the gain indicators within each graph while holding reconstruction losses fixed gives 234.18 expected overlaps in Qwen and 69.18 in OLMo, close to the observed 230 and 68. This comparison establishes neither independence nor a causal trade-off (Appendix~\ref{app:joint}).

\topic{Relative to which starting point?}
Before training on conclusions, Qwen already had 1,416 correct endings by construction and only 16 correct direct answers on 2,832 forms. On the full 500-key panels, including earlier failures, consolidation trailed rehearsal in reconstruction by 17.96 pp in Qwen and 12.20 in OLMo. Yet Qwen improved by 12.66 pp [10.69, 14.63] over its factual checkpoint. OLMo had no corresponding reference. Reallocating factual practice could explain part of the deficit relative to rehearsal.

\subsection{How often did a vote select a previously missed truth?}
The smaller models selected completed greedy chains. Could sampling and voting supply truths that greedy reconstruction missed? Seven of twelve planned Qwen3-4B-Base worlds met the practice screen. In each, the model tried eight chains per key and retained the first 800 admissions per world. Of 5,152 correct selections, 5,148 already had a correct greedy ending at the factual checkpoint.

Sampling did find a correct ending on 747 of 2,334 greedy misses. Only 6 won a correct vote, and 4 survived selection. All 4 had a sampled path with both steps correct. A disjoint set of 4 correct selections had no such path. The scan, vote and quota favored readily elicited answers. A miss under one procedure says little about what a different search could discover (Appendix~\ref{app:transfer}).

\subsection{What transfers to a combination left out of teaching?}\label{sec:teaching}
A new phrasing of an answer the learner studied tests access to a familiar conclusion. A stronger test withholds the combination itself. At eight 4B factual checkpoints, we compared two ways of teaching correct examples supplied by the world. A worked answer joined the mentor clause, the mentor's attribute and the conclusion. Separate teaching put the same target clauses under three prompts. The two conditions matched the concatenated lexical targets and their loss weights over 500 updates. Context and sequence boundaries differed.

We withheld 40 birth and 40 employment combinations per world. Individual facts could appear in training. Taught and held-out examples used separate people and mentor roles with matched answer histograms. We first scored the mentor's birth city or employer, before asking a further question about it.

\begin{table}[htbp]\centering
\caption{\textbf{Transfer depended on wording.} Correct intermediate admissions at six of eight votes on 640 held-out requests per condition. Gains are worked minus separate teaching in pp, with paired 95\% intervals across eight worlds. The 7 December plan designated the original wording as primary (Appendix~\ref{sec:scope}).}\label{tab:word}
\begingroup\small\setlength{\tabcolsep}{4.6pt}\renewcommand{\arraystretch}{1.15}%
\begin{tabular}{@{}lrrr@{}}
\toprule
Question & Separate & Worked & Gain (pp) \\
\midrule
Original & 6 & 279 & $42.66\;[26.34, 58.97]$ \\
Invitation to reason & 8 & 214 & $32.19\;[16.14, 48.24]$ \\
Paraphrase & 1 & 1 & $0.00\;[-0.56, 0.56]$ \\
\bottomrule
\end{tabular}
\endgroup\space
\end{table}

On the original wording, worked teaching yielded 279 correct admissions versus 6 after separate teaching. The advantage persisted after an invitation to reason. On a paraphrase, each policy yielded just 1 correct admission (Table~\ref{tab:word}). The paraphrase changed a possessive to a relative clause, moved the subject and made the employment answer type more explicit. Of 552 wrong admissions after worked teaching, 510 named the subject's own attribute. In a retrospective pairing, 214 of the 279 original successes now gave that error. The result limits a claim of general composition without isolating a single linguistic cause. Appendix~\ref{app:transfer} reports the additional wording controls and a development case with better transfer.
\FloatBarrier
\section{When a correct fact leads to a false lesson}\label{sec:reuse}
\subsection{Regeneration gained more and still finished behind}\label{sec:rehearsal}
The previous comparison tested whether the model could supply a premise. We next asked whether a model could use it to answer a harder question after further factual training. Both descendants of each of the eight 4B histories now started from the \emph{worked} teaching checkpoint. Even the learner assigned to separate rehearsal had already received worked teaching.

Over 352 updates, both branches put seven eighths of the logical loss weight on common factual instruction. The remaining eighth went to worked or separate rehearsal. Neither included the held-out combinations. On the original wording, regeneration (R) asked directly for the mentor's birth city or employer. Atomic reconstruction (A) first asked for the mentor's name, then for that person's attribute. Both procedures used the resulting name to request the country or headquarters city. We scored correct final admissions over all 640 requests, including stopped paths in the vote denominator.

\begin{table}[htbp]\centering
\caption{\textbf{Gain and final level.} Correct final admissions on 640 held-out requests per cell at six of eight votes, after separate or worked rehearsal. Gains are worked minus separate in pp with paired 95\% intervals over eight worlds. The last row subtracts atomic reconstruction from regeneration in each column.}\label{tab:rehearse}
\begingroup\small\setlength{\tabcolsep}{4.6pt}\renewcommand{\arraystretch}{1.15}%
\begin{tabular}{@{}lrrr@{}}
\toprule
Final outcome & Separate & Worked & Gain (pp) \\
\midrule
Regeneration (R) & 15 & 295 & $43.75\;[34.67, 52.83]$ \\
Atomic reconstruction (A) & 317 & 328 & $1.72\;[-1.23, 4.67]$ \\
R minus A (pp) & $-47.19$ & $-5.16$ & $42.03\;[31.51, 52.55]$ \\
\bottomrule
\end{tabular}
\endgroup\space
\end{table}

\begin{figure}[htbp]\centering
\includegraphics[width=.975\linewidth]{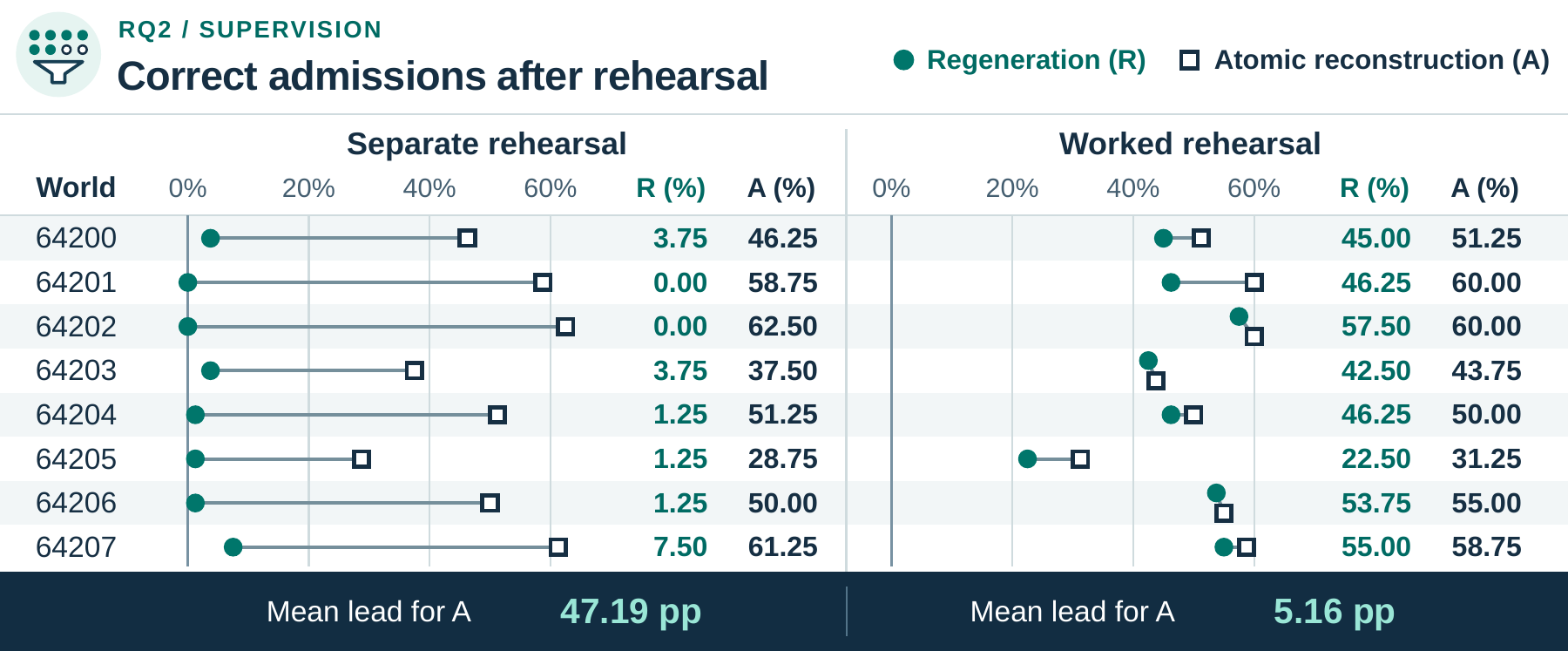}
\caption{\textbf{Regeneration narrowed the gap in every world.} Both policies started from worked teaching. Horizontal positions give correct admission rates on the same 80 requests per world. Nearby marks are offset vertically. After worked rehearsal, R trailed A by one correct admission in worlds 64203 (34 versus 35) and 64206 (43 versus 44).}\label{fig:rehearsal}
\end{figure}

Worked versus separate rehearsal raised correct admissions by 43.75 pp for regeneration (primary, 8 December plan, Appendix~\ref{sec:scope}) and 1.72 pp for atomic reconstruction. The gain for regeneration exceeded that for atomic reconstruction by $42.03$ pp [31.51, 52.55] in a retrospective comparison (Table~\ref{tab:rehearse}). Under separate rehearsal, R trailed A by 47.19 pp. After worked rehearsal, A still led by 5.16 pp on average and in every world (Figure~\ref{fig:rehearsal}).

Of 262 correct R admissions at the common start, worked rehearsal retained 162 versus 6 under separate rehearsal. On the other 378 requests, worked rehearsal yielded 133 correct admissions versus 9 under separate rehearsal. Both acquired the common new facts well. Worked rehearsal met all twelve practical criteria (Appendix~\ref{app:guards}). Fewer calls did not save tokens here. R allowed 64 tokens for its intermediate response, A allowed 16 for each elementary step and both allowed 16 to finish. After worked rehearsal, the recorded task totals were 208,560 tokens for R and 82,182 for A.

\topic{How much depended on obtaining the premise?}
In a separate diagnostic, we supplied the true birth city or employer and ran only the terminal call. A timeout left seven complete pairs. Of 560 requests, unaided R admitted 249 correct answers under worked rehearsal and 15 under separate rehearsal. With the true premise, the respective counts rose to 544 and 525. The paired gap shrank by 38.39 pp [24.41, 52.37]. Supplying the subject's own attribute instead gave just 22 correct original answers in each arm. The terminal response often followed whatever input it received. Bypassing the earlier steps also removed opportunities to stop and left little headroom on a correct input.

\subsection{Practicing the competing truth increased false admissions}\label{sec:effect}
A learner can retrieve a true attribute for the wrong person. Does practicing that fact make this error more likely to win a vote? We tested this prediction in a different 4B series, using the learners that had consolidated their own voted answers. Five worlds shared factual origins with the worked-teaching study, but these were different descendants. The 4 December plan specified a difference of changes in \emph{false} admissions as primary (Appendix~\ref{sec:scope}).

\topic{An active comparison.}
For a question about a mentor's employer, one copy practiced the subject's own employer, a competing truth. The matched copy practiced that subject's birthplace. Another subject filled the employer slot with the same truthful object. For the mentor's birthplace, the roles reversed. Before screening, we randomly oriented alternating cycles of subject assignments and gave the two copies complementary assignments (Appendix~\ref{app:protocol}). Corresponding slots matched in relation, object, rendered token count, template, position and dose.

Both copies started from identical weights and random states. Each studied 4,500 common new and 1,125 focal or older records twice over 352 updates. Each mixed competing and matched practice. Changing one assignment changed others, and an update could affect any request through shared weights. We estimate the contrast between the two batches as experienced by eligible requests.

\topic{A screen for recoverable premises.}
Before practice, we required a correct stored premise, a distinct competing attribute and recovery of the premise by R in at least five of eight attempts. Each world needed at least 12 eligible requests per relation. Seven of twelve planned worlds met both floors, contributing 323 requests from 255 people, including 68 with both questions. The other five had only 1, 3, 11, 11 and 7 eligible birth requests. They have no paired outcomes. After the first nine worlds had been assessed, an amendment allowed the study to resume after a setup failure (Appendix~\ref{app:protocol}).

\begin{table}[htbp]\centering
\caption{\textbf{Final answers after truthful practice.} Counts give correct admissions, false admissions and abstentions ($C/F/X$) on 323 eligible requests at six of eight votes. Percentages average seven worlds equally. Precision conditions on admission within each world. R denotes regeneration and A atomic reconstruction.}\label{tab:primary}
\begingroup\small\setlength{\tabcolsep}{4.6pt}\renewcommand{\arraystretch}{1.15}%
\begin{tabular}{@{}llrrrrr@{}}
\toprule
Procedure and role & Counts & C (\%) & F (\%) & X (\%) & Coverage (\%) & Precision (\%) \\
\midrule
R, competing & 37/252/34 & 12.47 & 77.68 & 9.84 & 90.16 & 13.81 \\
R, matched & 66/195/62 & 21.42 & 58.82 & 19.76 & 80.24 & 26.70 \\
A, competing & 169/41/113 & 51.01 & 13.64 & 35.35 & 64.65 & 77.71 \\
A, matched & 178/38/107 & 53.40 & 12.43 & 34.17 & 65.83 & 80.19 \\
\bottomrule
\end{tabular}
\endgroup\space
\end{table}

At test, each call allowed 16 tokens. Incorrect answers of the right type can propagate. An unresolved answer stopped that attempt. Six of eight attempts had to agree on a resolved \emph{final} answer. A false admission is a wrong answer that met this threshold, whether or not a quota would select it.

Errors were frequent even after matched practice (Table~\ref{tab:primary}). The false admission rate for R was 1.39\% at the screened start, 58.82\% after matched practice and 77.68\% after competing practice. For A, the rates were 7.95\%, 12.43\% and 13.64\%. The screen favored initial recovery by R. With no time-matched continuation free of practice, we cannot separate general drift, further training and regression from a selected starting point.

\begin{figure}[htbp]\centering
\includegraphics[width=.975\linewidth]{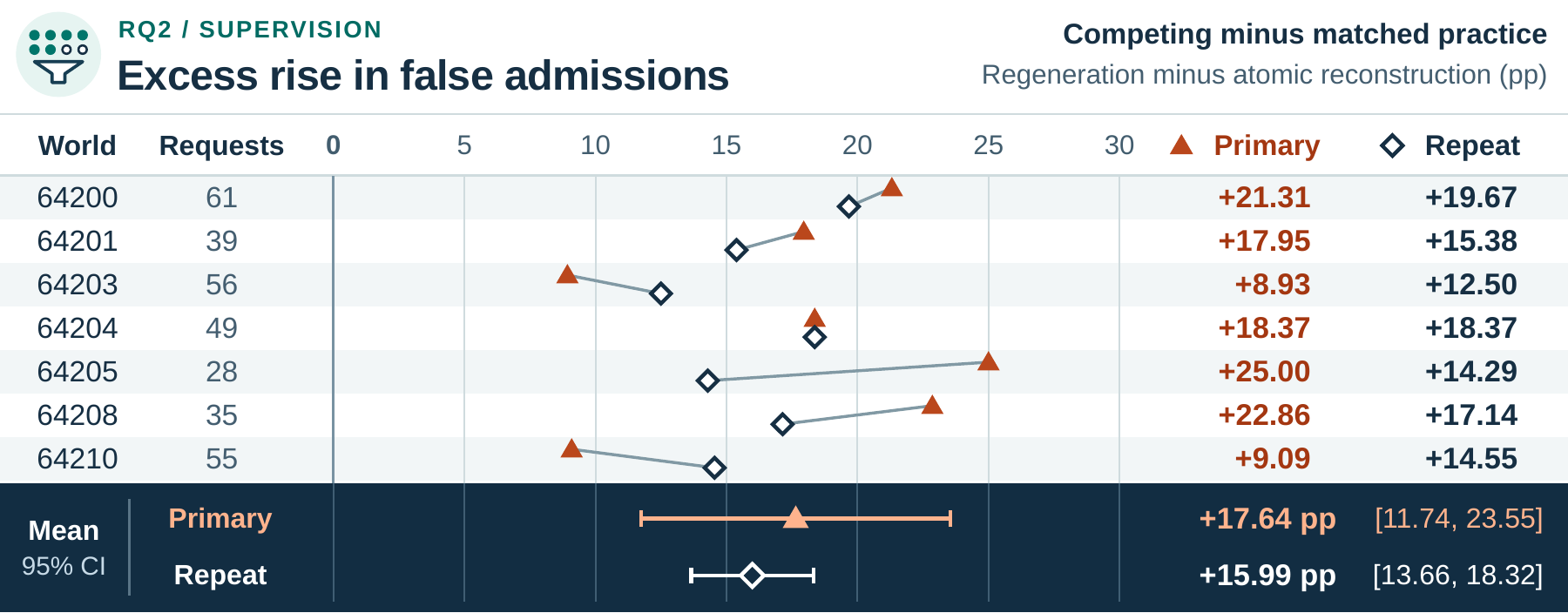}
\caption{\textbf{The interaction was positive in all seven eligible worlds.} Each row shows the increase in false admissions under competing versus matched practice for regeneration minus that for atomic reconstruction. The repeat uses eight fresh draws on the same weights. Vertical offsets distinguish samples. Bars show paired 95\% intervals for the equal-world means.}\label{fig:practice}
\end{figure}

The paired increase under competing versus matched practice was $+18.86$ pp [11.83, 25.89] for R and $+1.22$ pp [$-1.57$, 4.00] for A. The difference was $+17.64$ pp [11.74, 23.55], positive in all seven worlds. Weighting individual requests equally gives $100[(252-195)-(41-38)]/323=16.72$ pp. New draws on the same weights yielded $+15.99$ pp [13.66, 18.32] with equal world weights (Figure~\ref{fig:practice}). This checks sensitivity to sampling. The number of independent training histories stays the same.

\subsection{Which mistakes reached the proposed teaching set?}\label{sec:selection}
In the primary sample, 250 of 252 false admissions under competing practice and regeneration gave the endpoint associated with the subject's own attribute. In 244 of the 252, none of the eight attempts ended correctly. A verifier could reject every answer in such a list. To return the truth, it would need another source, such as a new attempt, retrieval or recomputation.

Would a perfect final lookup help? In a secondary analysis of a later sample, we applied the exact mapping offline to each premise the model proposed. Suppose the model names Nela's employer, Linden, when asked about her mentor Ivo's employer, Rowan. Every repetition of Linden now yields the same city, even when it is wrong for Rowan.

Across 646 regeneration lists (64 attempts per request and copy), lookup raised the number of correct endings from 7,485 to 7,702 out of 41,344. Yet fewer lists contained any correct ending (232 to 229), and more reached 48 votes for a wrong answer (434 to 471). All 434 remained false. Of the original abstentions, 6 became correct admissions and 37 became false ones. In all 37, at least 48 attempts had already supplied the subject's own attribute. Only one of these lists also gained correct endings (Appendix~\ref{app:diagnostics}).

We replayed the primary votes with a hypothetical quota. In each copy and procedure, a common ranking retained admissions up to a quarter of the eligible count. Pooling practice roles, R supplied 123 wrong labels in 156 slots versus 28 for A. The interaction per eligible request narrowed to $+6.79$ pp [$-0.72$, 14.31]. Both capacity and order matter (Appendices~\ref{app:voting} and~\ref{app:rosters}). We have no verified recipient outcomes for these post-practice 4B selections.
\FloatBarrier
\section{Better labels helped on dependent questions}\label{sec:recipient}
\subsection{Changing the lesson at a common start}
What happens when a recipient studies an erroneous label? In the smaller models, we compared ordinary consolidation with a branch that replaced each selected answer with its graph truth before training. All 10,400 selections matched in key and order. The intervention simultaneously removed errors and supplied correct targets. We had neither a deletion-only control nor a late repair intervention. Presentation order, cycling, targeted factual practice and token counts could differ.

Of 1,198 downstream questions per graph, we kept those whose two-step premise the ordinary learner had been taught incorrectly. Both branches answered the same questions. We scored greedy final answers without a vote.

\begin{table}[htbp]\centering
\caption{\textbf{Correcting a premise before training.} Truth substitution minus ordinary consolidation in pp, with paired 95\% intervals over 10 Qwen and 3 OLMo graphs. Direct scores use 3,196 forms per graph. Mislabeled keys contribute 6,906 and 1,072 forms, respectively, and their dependencies 2,858 and 448 questions per procedure. New facts use 3,600 forms per graph after further factual training.}\label{tab:recipients}
\begingroup\small\setlength{\tabcolsep}{4.6pt}\renewcommand{\arraystretch}{1.15}%
\begin{tabular}{@{}lrr@{}}
\toprule
Difference (pp) & Qwen, 10 graphs & OLMo, 3 graphs \\
\midrule
Direct accuracy & $19.25\;[16.87, 21.63]$ & $9.88\;[-1.38, 21.14]$ \\
Penalty eliminated & $19.58\;[18.41, 20.76]$ & $9.28\;[6.71, 11.85]$ \\
Net knowledge & $38.84\;[36.79, 40.88]$ & $19.16\;[8.33, 29.99]$ \\
Mislabeled keys, after teaching & $88.71\;[85.88, 91.53]$ & $78.20\;[66.61, 89.80]$ \\
Mislabeled keys, after practice & $26.38\;[20.60, 32.15]$ & $50.22\;[30.07, 70.37]$ \\
Dependent, regeneration & $72.77\;[63.92, 81.62]$ & $53.55\;[13.46, 93.65]$ \\
Dependent, atomic reconstruction & $-0.36\;[-2.68, 1.95]$ & $-4.08\;[-12.31, 4.15]$ \\
Procedure interaction & $73.13\;[64.66, 81.60]$ & $57.64\;[25.53, 89.74]$ \\
New facts after exposure & $-0.144\;[-1.027, 0.738]$ & $-0.139\;[-1.160, 0.882]$ \\
\bottomrule
\end{tabular}
\endgroup\space
\end{table}

With regeneration, truth substitution raised correct counts from 92 to 2,173 of 2,858 in Qwen ($+72.77$ pp) and from 18 to 260 of 448 in OLMo ($+53.55$ pp). With atomic reconstruction, counts fell from 1,307 to 1,294 in Qwen ($-0.36$ pp) and from 211 to 193 in OLMo ($-4.08$ pp). The retrospective interaction was positive in every graph (Table~\ref{tab:recipients}). R requests the corrected premise directly. A derives it from facts. We did not randomize errors.

Across all first-round direct questions, substituting truths for ordinary labels raised accuracy from 26.79\% to 46.05\% in Qwen and from 32.23\% to 42.10\% in OLMo. The historical net knowledge score also removes a penalty mechanically when all teaching labels are true. Raw accuracy measures what changed in the answers (Appendix~\ref{app:history}). On the originally mislabeled keys, the advantage persisted through the next factual phase but fell from 88.71 to 26.38 pp in Qwen and from 78.20 to 50.22 pp in OLMo.

\subsection{After exposure to new facts, differences were small}
We followed the ordinary and truth-substituted branches into their next factual phase. Each graph introduced 400 new people, each with a birthplace, employer and mentor. All 1,200 assignments were new. The relation types, locations and organizations were familiar. We tested three held-out wordings per fact after exposure.

Qwen answered 31,769 and 31,717 of 36,000 questions correctly under ordinary and substituted teaching, respectively. OLMo answered 9,800 and 9,785 of 10,800 correctly under ordinary and substituted teaching, respectively. Substitution minus ordinary teaching gave $-0.144$ pp for Qwen and $-0.139$ pp for OLMo. These endpoints lack a matched pretest and a continuation without the lesson. They establish neither equivalence nor how quickly either learner reached its score.

\subsection{A common lesson revealed no first-round timing advantage}\label{sec:future}
Did the histories that produced such different direct answers in Figure~\ref{fig:access} change how quickly learners reached a fixed recall criterion? We first compared consolidation with factual rehearsal.

At the pretrained start and after each round, a disposable copy learned 200 facts about reserved people. Employer and birth-city assignments alternated, using familiar relations and objects. The lesson was identical within a graph. We evaluated greedy recall on one held-out wording every ten updates through step 100. The first recorded step with at least 180 correct was the timing endpoint. We discarded the copy, so none of this instruction entered the continuing learner.

\begin{table}[htbp]\centering
\caption{\textbf{Common lesson after round one.} Means over 10 Qwen and 3 OLMo graphs. Steps give the first check with at least 180 of 200 correct. Loss averages 100 training updates. Final is recall at step 100. Pretrained is a separate run of the lesson from the original base model. Factual start precedes the 500 updates and was available only for Qwen.}\label{tab:copy}
\begingroup\small\setlength{\tabcolsep}{4.6pt}\renewcommand{\arraystretch}{1.15}%
\begin{tabular}{@{}llrrr@{}}
\toprule
Model & Starting point & Steps & Mean loss & Final (\%) \\
\midrule
Qwen & Pretrained & 67 & 1.35210 & 99.70 \\
Qwen & Factual start & 39 & 0.92482 & 99.90 \\
Qwen & Factual rehearsal & 38 & 0.96525 & 99.90 \\
Qwen & Consolidation & 38 & 0.97292 & 100.00 \\
Qwen & Truth substitution & 37 & 0.96914 & 99.95 \\
\addlinespace
OLMo & Pretrained & 50 & 1.11751 & 99.83 \\
OLMo & Factual rehearsal & 30 & 0.83798 & 100.00 \\
OLMo & Consolidation & 30 & 0.83660 & 100.00 \\
OLMo & Truth substitution & 30 & 0.83726 & 100.00 \\
\bottomrule
\end{tabular}
\endgroup\space
\end{table}

All 10 Qwen and 3 OLMo first-round pairs tied. In Qwen, 2 pairs reached criterion at step 30 and 8 at 40. All 3 OLMo pairs reached it at 30. The pretrained references averaged 67 and 50 steps, respectively (Table~\ref{tab:copy}). The Qwen factual checkpoint already averaged 39. Much of the apparent advantage over the pretrained reference was present before the model studied its conclusions.

At step 100, both policies averaged at least 99.90\% recall in each family. For trained histories, we have summary scores without step-zero measurements or full recall curves. Learners can differ between checks, begin closer to criterion or cross and fall back. The tie concerns the first recorded crossing at this resolution. It does not imply equal learning.

\begin{table}[htbp]\centering
\caption{\textbf{The same diagnostic after successive rounds.} Mean first observed steps at 90\% recall on 200 facts. Differences are consolidation (Cons.) minus factual rehearsal (Reh.) with paired 95\% intervals over 10 Qwen and 3 OLMo histories. Negative differences favor consolidation. All tied means zero in every pair, with no estimable Student interval. Loss averages the training losses over 100 updates.}\label{tab:stepdata}
\begingroup\small\setlength{\tabcolsep}{4.6pt}\renewcommand{\arraystretch}{1.15}%
\begin{tabular}{@{}lrrrrr@{}}
\toprule
Model & Round & Reh. & Cons. & $\Delta$ steps & $\Delta$ training loss \\
\midrule
Qwen & 1 & 38 & 38 & all tied & $0.00768\;[-0.00487, 0.02023]$ \\
Qwen & 2 & 30 & 34 & $4.00\;[0.31, 7.69]$ & $0.00841\;[0.00142, 0.01541]$ \\
Qwen & 3 & 30 & 31 & $1.00\;[-1.26, 3.26]$ & $0.01082\;[0.00697, 0.01467]$ \\
\addlinespace
OLMo & 1 & 30 & 30 & all tied & $-0.00138\;[-0.01407, 0.01131]$ \\
OLMo & 2 & 30 & 30 & all tied & $0.00026\;[-0.02227, 0.02278]$ \\
OLMo & 3 & 30 & 30 & all tied & $0.00588\;[-0.00640, 0.01816]$ \\
\bottomrule
\end{tabular}
\endgroup\space
\end{table}

The diagnostic was part of the original evaluation. The policy comparisons across rounds are retrospective and reuse histories and lessons. Qwen consolidation took 4 more updates on average at round two and 1 more at round three (Table~\ref{tab:stepdata}). Its mean training loss was higher in all ten histories at round three. OLMo's times remained tied. All histories in these pairs reached criterion before the horizon. Appendix~\ref{app:lessons} gives graph-level times, reference comparisons and terminal scores.

Did correcting labels help on this same lesson? Truth substitution versus ordinary consolidation shifted the first recorded crossing by $-1.00$ updates $[-5.06,3.06]$ in Qwen and zero in OLMo. The benefit on dependent questions did not translate into a clear timing advantage.
\FloatBarrier
\section{Related work}\label{sec:related}
\topic{Improvement across iterations.}
STaR trains on rationales that led to correct answers, including retries with the answer supplied \citep{star}. SPIN uses generations from earlier model iterations alongside human demonstrations \citep{spin}. Such designs motivate a question about the next iteration. Has the system become better at producing useful changes? In agent harnesses, \citet{surina} compared original and evolved editors on common targets. Task gains did not consistently translate into better edits. Here the proposed change is a training example. We can examine whether a correct answer was available, won a vote and survived a quota before asking what a recipient learned.

\topic{Making expensive answers easier to obtain.}
Context distillation trains a model to reproduce answers without the instructions or scratch work used to obtain them \citep{snell}. Sharpening formalizes how self-verification can concentrate probability on preferred responses \citep{huang}. Training on intermediate explanations can also support a student \citep{hsieh}. Our consolidation comparison keeps the earlier two-step test alongside the new direct test. A gain in one can coexist with a relative cost in the other on exactly the same questions.

\topic{Composition and factual access.}
How a question is phrased changes the knowledge a probe elicits \citep{jiang,rev}. Holding combinations out of instruction tests systematic generalization \citep{lake}. Explicit decomposition can narrow the gap between answering component questions and answering their composition \citep{press}. Multi-hop factual shortcuts can also affect the outcome of an edit \citep{ju}. In continual factual training, varied presentations can improve retention of earlier facts \citep{oneill}. Our matched practice design instead fixes objects and slot formats while changing whose facts recur. The unit of interest is an incorrect downstream answer supported by several attempts.

\topic{From a vote to a useful update.}
Self-consistency aggregates over sampled reasoning paths \citep{wang}. A correct candidate in a finite sample is a weaker requirement \citep{chen}. Stable preferences for particular answers can explain substantial wrong agreement \citep{wrong}. Neither availability nor agreement measures the value of training on a selected example. LESS estimates influence on a target task \citep{less}. SEAL rewards generated edits using the updated model's performance \citep{seal}. We intervene directly on the proposed labels in the smaller models and ask where a behavioral benefit appears.

\topic{Transfer and adaptation.}
Continual learning distinguishes test accuracy, transfer and forgetting \citep{gem}. Meta-learning can explicitly optimize performance after further gradient updates \citep{finn}. We keep the training algorithm fixed and measure subsequent learning under common instruction. The distinction between performing and improving is familiar. Our evidence concerns where the two measurements diverge along a particular route through self-generated data.
\section{Discussion and conclusion}\label{sec:conclusions}
An answer can solve one problem, serve as a premise for another and become a lesson for a recipient. Each role calls for a different test.

\topic{RQ1. What became easier?}
Studying conclusions made them much easier to state in new words. The advantage over factual rehearsal was far smaller outside the teaching list. In the separate 4B study, greedy reconstruction already reached nearly every truth that sampling and voting selected.

\topic{RQ2. What survived reuse?}
Most direct gains coexisted with correct reconstruction under both policies. On a minority of the same questions, only rehearsal yielded a correct ending. Consolidation devoted less practice to elementary facts, and Qwen improved over its own factual start on the full panel. These results leave open how the model arrived at either answer.

Worked rehearsal helped regeneration more than atomic reconstruction, yet atomic reconstruction still finished ahead. The procedures differed in cues and computation. In the separate practice experiment, competing practice increased false admissions more under regeneration. In 244 of 252 such errors under competing practice and regeneration, the vote had no correct answer to choose. In the later sample, exact lookup reinforced agreement on wrong endings when the premise was wrong. A quota narrowed the interaction per eligible request. How recipients would learn from those 4B selections remains unknown.

\topic{RQ3. What did the recipient gain?}
Correcting labels before training helped smaller recipients answer questions that reused those labels directly. We saw no corresponding gain when recipients reconstructed the premise from its parts. Neither correcting the labels nor studying conclusions instead of rehearsing facts gave a consistent first-round timing advantage on the common lesson. Ten-update checks, missing initial scores and near-ceiling final recall leave differences in learning trajectories unresolved.

The worlds made every label checkable. Our authentic-data screens yielded no qualifying paired practice estimate (Appendix~\ref{app:transport}). The open question for recursive self-improvement is whether a better answer helps a learner produce a \emph{better next lesson}. A direct test would cross earlier and later lessons with both sets of learners at equal budgets, include ordinary continuation for each learner and evaluate the lessons the recipients then generate. The present experiments test parts of that cycle separately.

\subsection*{Code and Data Availability}\phantomsection\addcontentsline{toc}{section}{Code and Data Availability}\label{sec:availability}
The companion repository (\url{https://github.com/relooking/RSI-A}) contains analysis code, normalized synthetic records and study summaries for reproducing selected contrasts offline and reanalyzing resolved responses. Some later measurements survive only as summaries. The package omits raw generations, checkpoints and complete training states, so training can be reconstructed only in part. The manuscript source includes editable tables and figures.

\begingroup\small
\topic{Ethical scope.}
The people in the synthetic worlds and opening example are fictional. We report authentic-data results in aggregate. Agreement alone cannot protect individuals against consistent misattribution.\par\endgroup
\clearpage
\FloatBarrier
\ifdim\pagetotal>\dimexpr\textheight-145pt\relax\newpage\fi
\phantomsection\addcontentsline{toc}{section}{References}
\begingroup\small\setlength{\bibsep}{5pt}%

\endgroup
\par\medskip
\ifdim\pagetotal>\dimexpr\textheight-253pt\relax\newpage\fi
\subsection*{Guide to the technical appendices}
\phantomsection\addcontentsline{toc}{section}{Guide to the technical appendices}
\begingroup\small
\renewcommand{\arraystretch}{1.1}
\newcommand{\entry}[2]{\ref{#1} & \hyperref[#1]{#2} & \pageref{#1}\\}
\noindent\begin{tabular*}{\linewidth}{@{}l@{\hspace{1em}}l@{\extracolsep{\fill}}r@{}}
\toprule
 & Topic & Page\\
\midrule
\entry{sec:framework}{What an answer, a vote and a lesson measure}
\entry{app:access}{Small-model training, prompts and paired outcomes}
\entry{app:transfer}{Selection, held-out combinations and rehearsal checks}
\entry{app:protocol}{Truthful practice, eligibility and amendments}
\entry{app:paired}{Paired practice estimates, sensitivity and smaller-model comparison}
\entry{app:diagnostics}{Errors, supplied records and candidate availability}
\entry{app:voting}{Vote thresholds and finite-list probabilities}
\entry{app:rosters}{Quotas and alternative rankings}
\entry{app:history}{Recipient exposures and outcomes}
\entry{app:checking}{Checking costs, stabilization and correction}
\entry{app:lessons}{Common-lesson measurements by graph}
\entry{app:transport}{Tests on authentic data}
\entry{sec:scope}{Study designs, dated protocols and question map}
\bottomrule
\end{tabular*}\par
\endgroup
\appendix
\section{What an answer, a vote and a lesson measure}\label{sec:framework}

\subsection{One round of self-training}
Let $h$ denote a learner's history through a particular checkpoint. Its memory includes parameters $\theta_h$ and, for the experimental system, a record $L_h$ of selected key--answer pairs. A key $x$ identifies a subject and a requested relation. A fixed world supplies a true answer $y^*(x)$, which the scoring system can consult. The learner is trained on examples, without general access to the world's answer table.

A procedure $r$ turns memory into feedback by producing a sequence of answers $T=(z_1,\ldots,z_d)$. We denote its ending by $Y$. An unresolved step stops the trajectory and gives $Y=\bot$. A voting rule $g$ determines admission from a list of trajectories. Selection $s$ acts on admitted answers across keys. Updating $\mathcal{U}$ takes the resulting material, together with other training data $B$, and changes the learner. A possible round has the form
\begin{align}
 T_{xi}&\sim P_r(\,\cdot\mid x,\theta_h,L_h),\qquad i=1,\ldots,m,\\
 a_x&=g(T_{x1},\ldots,T_{xm}),\qquad
 D=s\bigl(\{(x,a_x):a_x\ne\bot\}\bigr),\\
 (\theta_{h'},L_{h'})&=\mathcal{U}(\theta_h,L_h,D,B).
\end{align}
This notation specifies inputs and outputs. The same weights can perform several roles. In ordinary regeneration, $r$ cannot read the stored answer even though that answer helped determine the weights. We explicitly flag interventions that do supply a record or consult world truth.

Three objectives follow. A system might aim to solve $x$ now, select $D$ to benefit a fixed recipient, or improve that recipient's response to a subsequent lesson. A self-training policy can improve one objective and damage another. For example, discarding all but the easiest exercises may give a recipient flawless labels on relations it already knows. It may also remove all practice with the unfamiliar compositions on tomorrow's test.

\subsection{Access is relative to the question and budget}
An access procedure $b$ specifies the prompts, number of calls, allowed evidence and rule for extracting a solution. Let $H_b(x,h)$ mean that it returned the truth on the recorded trial. For a selected answer $a_x$, an operational count of correct selections beyond that particular trial is
\begin{equation}
 N_b=\sum_{(x,a_x)\in D}\mathbf 1\{a_x=y^*(x)\}\,[1-H_b(x,h)].
 \label{eq:reach}
\end{equation}
The checkpoint in Equation~\eqref{eq:reach} precedes consolidation. With a deterministic greedy chain, $N_b$ asks how many true labels the specified greedy procedure failed to provide. It cannot certify that no alternative prompt, sample or already learned procedure could provide them. Indeed, the learner may have just sampled them during selection. When $b$ is stochastic, $N_b$ itself varies with the access sample.

Access after consolidation is another variable. We can ask directly for the intermediate on a fresh wording, or require its use in a further question. A correct city reached through the wrong employer is a success under endpoint scoring and a failure under path scoring. One does not recover the latter score from the former. A further distinction separates memorizing a taught composite from producing a composition whose constituents were taught but whose combination was withheld. We use \emph{reuse} behaviorally for successfully making an intermediate available to a subsequent step. This does not require that a particular training example caused the answer.

\subsection{From sampled answers to admission}
For a list of size $m$, let $n_y$ count occurrences of resolved final name $y$. We admit a unique leading name when its count reaches $k$, with $k>m/2$. Otherwise the rule abstains. The outcomes are
\begin{align}
 C&=\mathbf 1\{n_{y^*}\ge k\},&
 F&=\mathbf 1\{\max_{y\notin\{y^*,\bot\}}n_y\ge k\},&
 X&=1-C-F. \label{eq:gate}
\end{align}
An empty maximum in Equation~\eqref{eq:gate} is zero. The usual thresholds are $(m,k)=(8,6)$. Neither a stop nor agreement on the absence of an answer supplies a vote for a resolved name. Every trajectory still occupies one of the eight positions. The system uses counts to decide admission. Only the analysis uses truth to distinguish $C$ from $F$.

Coverage is the mean of $C+F$. Precision is the fraction correct \emph{among} admissions. When coverage is zero, precision is undefined. Unconditional $F$ answers a different question from $1-\text{precision}$. A policy can decrease the latter and increase $F$ by attempting many more answers. Likewise, an increase in $F$ can come from fewer abstentions even if the correct rate is unchanged. For these reasons, we report the complete partition.

Let $H=\mathbf 1\{n_{y^*}>0\}$. Every selector restricted to returning a member of this list has correct indicator bounded above by $H$. A selector given the truth can attain $H$ if it may abstain freely and need only maximize the number correct. The bound also applies to a selector conditioned on another model's scores, provided it cannot introduce a new answer. A checker that writes a replacement, or asks for another path, has changed the candidate list.

\subsection{From a key to a lesson}
Even under a fixed voting rule, the useful unit changes under a budget. A scan may stop early, a quota can exclude an admitted key, and training can repeat different keys different numbers of times. Let $S_x$ signal selection, and let $d_x$ count presentations to the optimizer. The number of false admissions, the number of wrong distinct lessons, and the number of presentations of a wrong target are respectively
\[
 \sum_x F_x,\qquad \sum_x S_x F_x,\qquad \sum_x d_x S_x F_x .
\]
They coincide only under restrictive conditions. Even the last quantity does not specify the gradient. A different prefix changes the conditional probability of exactly the same target token. The sequencing of true and false targets and the surrounding examples matter to the shared update.

For an interpretable decision comparison, we sometimes value one correct answer at one unit, a wrong one at $-\lambda$, and an abstention at zero. Then $U_\lambda=\sum(C-\lambda F)$ on the specified support, or the corresponding sum after selection. The subscript two denotes an illustrative choice at which one error cancels two correct answers. We always identify whether the score counts units or is divided by opportunities. This utility is useful for pricing a trade between precision and coverage. It is neither the training loss nor the measured effect on a recipient.
\subsection{What a pretest can and cannot remove}
For a future lesson $\ell$ and budget $b$, let $B_i$ be recipient $i$'s pretest score. Let $Y_i(o,b)$ be its score after equally long ordinary training without that lesson. The incremental response is $\tau_i=Y_i(\ell,b)-Y_i(o,b)$. If $\Delta$ takes recipient 1 minus recipient 0, then
\begin{equation}
 \Delta Y(\ell,b)=\Delta B+\Delta\{Y(o,b)-B\}+\Delta \tau .
 \label{eq:learning}
\end{equation}
A pretest removes the first term. The second remains if ordinary training changes the two learners' scores differently. A matched continuation for each recipient at the same budget would identify the last term under those training policies. The first observed threshold in Section~\ref{sec:future} is a different endpoint and cannot recover $\Delta \tau$. Across doses, a comparison could also track previously missed items, retest untouched facts and probe whether a reliable correction survives distraction and supports a later answer.
\FloatBarrier
\section{Previously solved keys and the factual alternative}\label{app:access}

\subsection{Training both small models}\label{app:settings}
We used the following base model revisions. The third belongs to the separate 4B studies in Appendices~\ref{app:transfer} and~\ref{app:protocol}.
\begin{center}\small\ttfamily
\begin{tabular}{@{}ll@{}}
Qwen/Qwen3-0.6B-Base & da87bfb608c14b7cf20ba1ce41287e8de496c0cd\\
allenai/OLMo-2-0425-1B & a1847dff35000b4271fa70afc5db10fd29fedbdf\\
Qwen/Qwen3-4B-Base & 906bfd4b4dc7f14ee4320094d8b41684abff8539
\end{tabular}
\end{center}
We verified identical first-round facts on graphs 10--12, shared by OLMo (10--12) and the smaller Qwen (10--19). Both families used three rounds and the same optimization settings (Table~\ref{tab:training}). We trained all parameters with 8-bit AdamW, FP32 master weights and BF16 autocast. We clipped the global gradient norm at 1, set weight decay to zero and used a microbatch and effective batch of 32 records, without accumulation. We allowed a partial last factual batch. Each phase began with a fresh optimizer and schedule. Both states persisted across the two epochs of each factual phase.

\begin{table}[htbp]\centering
\caption{\textbf{Executed settings for Qwen 0.6B and OLMo 1B.} Updates per phase per learner. Linear warmup increased the rate from $1/50$ of peak on the first update to peak on update 50 and held it constant thereafter.}\label{tab:training}
\small\renewcommand{\arraystretch}{1.15}
\begin{tabular}{@{}lrrl@{}}
\toprule
Phase & Updates & Learning rate & Schedule\\
\midrule
First factual instruction & 350 & $3\times10^{-5}$ & 50-step warmup\\
Later factual instruction, per round & 352 & $3\times10^{-5}$ & 50-step warmup\\
Factual rehearsal or consolidation & 500 & $3\times10^{-5}$ & 50-step warmup\\
Truth substitution or filtering & 500 & $3\times10^{-5}$ & 50-step warmup\\
Common lesson on a fresh copy & 100 & $3\times10^{-5}$ & Constant from start\\
\bottomrule
\end{tabular}
\end{table}

The first factual phase covered 400 people, 399 mentor links and the geography in Appendix~\ref{app:protocol}. We sampled 1, 2, 4 or 8 distinct documents per person fact from 12 templates and used 8 for each geography fact. Exposure counts gave 5,572 records per epoch. In each later round, we added 400 people with three facts each, yielding 4,500 documents plus 1,125 drawn without replacement from earlier factual documents. We trained for two shuffled epochs each time. The update counts follow from the exposure records, replay rule and batch size. A complete ordered log of factual minibatches was unavailable.

We averaged the causal loss over nonpadding target tokens, including question text. For factual and conclusion records, we tokenized without added special tokens, appended the end-of-sequence token and required a total length of at most 64 tokens. For general text, we used the first 64 tokens without appending an ending. The first consolidation cycled through six forms per selected key (four statements and two questions). Targeted rehearsal prioritized a subject fact matching the answer type, then other subject facts, then a named mentor's relevant fact, skipping duplicates within the targeted set. Uniform rehearsal sampled from the factual documents. Qwen also had a reference branch with no additional updates at this point. OLMo did not.

\subsection{Prompts, answer passing and supervised text}
The following example comes from Qwen graph 10. The two direct prompts are verbatim. Each displayed \texttt{A:} begins a new line. The prompt ends immediately after the colon. We supplied no demonstration, system message or other prefix.
\begin{quote}\small\ttfamily\raggedright
Q: Where does Baprei Pemvu\textquotesingle{}s mentor work?\\
A:\\[4pt]
Q: Name the organisation that employs the mentor of Baprei Pemvu.\\
A:
\end{quote}
The elementary prompts below instantiate the executed templates. We show the first greedy pass's recorded completions after the colons, including the leading space. The second prompt received only the resolved name from the first answer.
\begin{quote}\small\ttfamily\raggedright
Q: Who acts as a mentor to Baprei Pemvu?\\
A: Kride Mimom\\[4pt]
Q: What organisation does Kride Mimom work for?\\
A: Sobren Guild
\end{quote}
Pairing the selected answer with a consolidation template gives this training example
\begin{quote}\small\ttfamily\raggedright
Q: Where is Baprei Pemvu\textquotesingle{}s mentor employed?\\
A: Sobren Guild
\end{quote}
For the common lesson, we reconstructed the first assignment from graph 10's seed, reserved-name rules, organization list and first held-out template. Its prompt and gold completion were
\begin{quote}\small\ttfamily\raggedright
Q: At which organisation is Sheisus Brouvigou employed?\\
A: Helhain Holdings
\end{quote}
These are the original synthetic names. We preserved the templates' spelling. The last example shows a target. We have no recorded prediction for it. We used left padding and greedy decoding with at most 16 new tokens per call, stopping at a newline, end of sequence or the limit. We extracted the first line, trimmed it and compared the whole normalized string to the gold name. Normalization applied Unicode NFKC, lowercasing, whitespace collapse, edge punctuation trimming and removal of a leading \emph{the}. At each elementary step, we required a known name of the correct type. An unresolved answer stopped the chain. A resolved but wrong name could continue.

\subsection{Reconstructing the paired observations}
Within model and graph, we joined the initial greedy test and the separate selection pass by subject and relation. We checked the ordered pool, matched the first 800 completed chains from the selection pass to the actual accepted list and verified both hops against elementary graph facts. Both passes used the same weights. The initial evaluation alone could not reconstruct the teaching list.

We regenerated the 500-key first-round panel from its seed and verified it against the union of recorded probe keys. We recovered every completed greedy ending before the premise recheck, including rejected completions. A missing completion on the known panel counted as incorrect. The completed and correct counts agreed with the recorded panel metrics. For every eligible key, both branches had exactly the two ordered wording identifiers 0 and 1, the same prompt strings and the same gold answer. We recomputed direct correctness from the predictions. No duplicate or unmatched evaluation keys entered the join. The normalized records retain two correctness bits in wording order and a resolved ending or failure per policy (Table~\ref{tab:accessraw}).

\begin{table}[htbp]\centering
\caption{First-round counts, factual rehearsal/consolidation. Keys are selected, twice valid and in the preassigned panel. Direct counts correct answers on two forms per key. Chain counts correct endings on one attempt per key. Full chain uses all 500. $I$ is the direct change minus the chain change in pp (consolidation minus rehearsal).}\label{tab:accessraw}
\begingroup\small\setlength{\tabcolsep}{4.6pt}\renewcommand{\arraystretch}{1.15}%
\begin{tabular}{@{}lrrrrrr@{}}
\toprule
Model & Graph & Keys & Direct & Chain & $I$ (pp) & Full chain \\
\midrule
Qwen & 10 & 144 & 0/258 & 140/111 & 109.72 & 440/329 \\
Qwen & 11 & 165 & 2/309 & 161/134 & 109.39 & 423/359 \\
Qwen & 12 & 129 & 0/249 & 124/104 & 112.02 & 430/339 \\
Qwen & 13 & 124 & 0/187 & 120/104 & 88.31 & 432/336 \\
Qwen & 14 & 164 & 2/236 & 159/138 & 84.15 & 438/342 \\
Qwen & 15 & 143 & 1/266 & 140/116 & 109.44 & 431/337 \\
Qwen & 16 & 142 & 2/274 & 138/116 & 111.27 & 438/335 \\
Qwen & 17 & 130 & 0/249 & 122/104 & 109.62 & 426/345 \\
Qwen & 18 & 145 & 2/232 & 141/124 & 91.03 & 423/351 \\
Qwen & 19 & 130 & 0/249 & 124/106 & 109.62 & 442/352 \\
\addlinespace
OLMo & 10 & 204 & 0/377 & 197/176 & 102.70 & 438/378 \\
OLMo & 11 & 207 & 0/282 & 197/178 & 77.29 & 449/394 \\
OLMo & 12 & 190 & 1/297 & 179/167 & 84.21 & 440/372 \\
\bottomrule
\end{tabular}
\endgroup\space
\end{table}

Let $d_{gc}$ count correct direct forms, $a_{gc}$ correct chain endings and $n_g$ eligible keys for graph $g$ and condition $c$. If $c=1$ denotes consolidation and $0$ factual rehearsal, the contribution to Equation~\eqref{eq:common} is
\[
 100\frac{d_{g1}-d_{g0}-2(a_{g1}-a_{g0})}{2n_g}.
\]
Doubling the chain counts puts both scores on the same scale. The pooled ratios are $2{,}924/2{,}832$ and $1{,}059/1{,}202$. Omitting one Qwen graph at a time gives mean interactions of 102.50--105.60 pp. After consolidation, direct accuracy minus chain accuracy was $+7.13$ pp $[-0.84,15.10]$ in Qwen and $-7.16$ pp $[-37.48,23.16]$ in OLMo.

\subsection{Which direct gains accompanied a correct chain ending?}\label{app:joint}
For key $i$, let $D$ count correct wordings and $C$ indicate a correct ending. Subscripts $R,C$ denote Rehearsal and Consolidation. We paired outcomes retrospectively and defined
\[
 G(i)=\mathbf 1\{D_C(i)>D_R(i)\},\qquad
 L(i)=\mathbf 1\{C_R(i)=1,\ C_C(i)=0\},\qquad
 J=\sum_i G(i)L(i).
\]
Table~\ref{tab:gains} divides $J$ by all direct gains. Restricting the denominator to gains with a correct rehearsal ending gives $230/1{,}303$ (17.7\%) and $68/557$ (12.2\%). These counts pool keys within each model. Table~\ref{tab:access} weights graphs equally.

\begin{table}[htbp]\centering
\caption{\textbf{Paired outcomes on taught, twice-derived panel keys.} Rows give factual rehearsal and columns consolidation. Each pair gives (correct wordings, correct ending). Wrong and incomplete chains score zero. Bold cells count keys with neither wording correct under rehearsal and both correct under consolidation, given a correct rehearsal ending.}\label{tab:same}
\begingroup\small\setlength{\tabcolsep}{4.6pt}\renewcommand{\arraystretch}{1.15}%
\setlength{\tabcolsep}{3.0pt}\renewcommand{\arraystretch}{1.1}
\noindent\begin{tabular}{@{}lrrrrrrr@{}}
\toprule
\multicolumn{8}{c}{\textbf{Qwen3-0.6B-Base}}\\
\cmidrule(lr){1-8}
Reh. & $(0,0)$ & $(1,0)$ & $(2,0)$ & $(0,1)$ & $(1,1)$ & $(2,1)$ & All\\
\midrule
$(0,0)$ & 0 & 2 & 11 & 2 & 6 & 26 & 47 \\
$(1,0)$ & 0 & 0 & 0 & 0 & 0 & 0 & 0 \\
$(2,0)$ & 0 & 0 & 0 & 0 & 0 & 0 & 0 \\
$(0,1)$ & 15 & 28 & \textbf{202} & 49 & 154 & \textbf{913} & 1,361 \\
$(1,1)$ & 0 & 1 & 0 & 0 & 0 & 6 & 7 \\
$(2,1)$ & 0 & 0 & 0 & 0 & 0 & 1 & 1 \\
\midrule
All & 15 & 31 & 213 & 51 & 160 & 946 & 1,416 \\
\bottomrule
\end{tabular}\hfill
\begin{tabular}{@{}lrrrrrrr@{}}
\toprule
\multicolumn{8}{c}{\textbf{OLMo-2-0425-1B}}\\
\cmidrule(lr){1-8}
Reh. & $(0,0)$ & $(1,0)$ & $(2,0)$ & $(0,1)$ & $(1,1)$ & $(2,1)$ & All\\
\midrule
$(0,0)$ & 0 & 5 & 4 & 0 & 8 & 11 & 28 \\
$(1,0)$ & 0 & 0 & 0 & 0 & 0 & 0 & 0 \\
$(2,0)$ & 0 & 0 & 0 & 0 & 0 & 0 & 0 \\
$(0,1)$ & 3 & 19 & \textbf{49} & 13 & 182 & \textbf{306} & 572 \\
$(1,1)$ & 0 & 0 & 0 & 0 & 0 & 1 & 1 \\
$(2,1)$ & 0 & 0 & 0 & 0 & 0 & 0 & 0 \\
\midrule
All & 3 & 24 & 53 & 13 & 190 & 318 & 601 \\
\bottomrule
\end{tabular}
\endgroup\space
\end{table}

Rehearsal alone gave the correct ending on 246 Qwen and 71 OLMo keys. Consolidation alone did so on 34 and 19. With $G$ gains and $L$ losses among $N$ keys, the sharp bounds are $\max(0,G+L-N)\le J\le\min(G,L)$. The pooled margins therefore allow 178--246 and 55--71 overlaps.

In graph $g$, let $G_g$, $L_g$ and $J_g$ count gains, losses and their overlap among $n_g$ keys. Under a uniform permutation of gains within $g$, each fixed loss overlaps a gain with probability $G_g/n_g$. Thus $\mathbb E[J]=\sum_g G_gL_g/n_g$ by linearity, even when questions share a history. Restricting the shuffle and margins to correct rehearsal endings gives 234.14 and 69.08 expected overlaps. Only 68 and 16 keys lacked gains.

\topic{A stricter direct gain.}
Let $B$ denote $(0,1)$ under Rehearsal and $E_0,E_1$ denote $(2,0),(2,1)$ under Consolidation. The set $S=B\cap(E_0\cup E_1)$ requires a correct rehearsal ending and a gain from zero to two wordings. Write $x=|B\cap E_0|$ for losses and $y=|B\cap E_1|$ for retentions.

\begin{table}[htbp]\centering
\caption{\textbf{Zero to two correct wordings, conditional on a correct rehearsal ending.} The final column gives $100y/(x+y)$. Totals pool keys across graphs.}\label{tab:join}
\small\renewcommand{\arraystretch}{1.1}
\begin{tabular}{@{}lrrrrrrrrr@{}}
\toprule
Model & Graph & $N$ & $|B|$ & $|E_0|$ & $|E_1|$ & $x$ & $y$ & $|S|$ & Correct (\%)\\
\midrule
Qwen & 10 & 144 & 140 & 24 & 103 & 23 & 100 & 123 & 81.30 \\
Qwen & 11 & 165 & 159 & 28 & 124 & 28 & 119 & 147 & 80.95 \\
Qwen & 12 & 129 & 124 & 23 & 98 & 23 & 93 & 116 & 80.17 \\
Qwen & 13 & 124 & 120 & 10 & 61 & 10 & 60 & 70 & 85.71 \\
Qwen & 14 & 164 & 157 & 15 & 66 & 14 & 64 & 78 & 82.05 \\
Qwen & 15 & 143 & 139 & 24 & 105 & 23 & 102 & 125 & 81.60 \\
Qwen & 16 & 142 & 137 & 24 & 112 & 22 & 109 & 131 & 83.21 \\
Qwen & 17 & 130 & 122 & 24 & 99 & 23 & 93 & 116 & 80.17 \\
Qwen & 18 & 145 & 139 & 17 & 79 & 15 & 77 & 92 & 83.70 \\
Qwen & 19 & 130 & 124 & 24 & 99 & 21 & 96 & 117 & 82.05 \\
\textbf{Qwen} & All & 1,416 & 1,361 & 213 & 946 & 202 & 913 & 1,115 & 81.88 \\
\midrule
OLMo & 10 & 204 & 197 & 23 & 152 & 22 & 147 & 169 & 86.98 \\
OLMo & 11 & 207 & 197 & 16 & 65 & 14 & 63 & 77 & 81.82 \\
OLMo & 12 & 190 & 178 & 14 & 101 & 13 & 96 & 109 & 88.07 \\
\textbf{OLMo} & All & 601 & 572 & 53 & 318 & 49 & 306 & 355 & 86.20 \\
\bottomrule
\end{tabular}
\end{table}

Both policies gave the correct ending on 913 of the 1,115 Qwen keys in $S$ and 306 of the 355 OLMo keys. Only Rehearsal did so on the remaining 202 and 49 keys, respectively (Table~\ref{tab:join}). The other 28 and 19 losses in $J$ accompanied one additional correct wording. From the Qwen margins alone, $x$ could range from 158 to 213 and $y$ from 891 to 946. Pairing resolves both counts.

\headingroom{76pt}
Weighting graphs equally within $S$ gave 82.09\% correct and 17.91\% incorrect for Qwen, 85.62\% and 14.38\% for OLMo. Omitting one graph at a time gave pooled success rates of 81.63--82.08\% and 85.37--87.41\%. Even in OLMo, where graph 10 supplied 169 of 355 keys, correct endings predominated in every graph. Neither outcome identifies the internal procedure used.

\subsection{Alternative eligibility rules}

\begin{table}[htbp]\centering
\caption{Sensitivity of direct access to the pre-update support. Counts are correct forms under factual rehearsal and consolidation. Each key supplies two forms. Differences in pp are consolidation minus rehearsal, with paired 95\% intervals over 10 Qwen and 3 OLMo graphs. These sets overlap.}\label{tab:supports}
\begingroup\small\setlength{\tabcolsep}{4.6pt}\renewcommand{\arraystretch}{1.15}%
\begin{tabular}{@{}llrrrr@{}}
\toprule
Model & Support & Forms & Rehearsal & Consolidation & Change (pp) \\
\midrule
Qwen & Prior & 17,702 & 68 & 8,392 & $47.00\;[44.20, 49.80]$ \\
 & Selected & 9,094 & 33 & 8,085 & $88.53\;[83.02, 94.03]$ \\
 & Both ends & 9,056 & 33 & 8,050 & $88.52\;[83.01, 94.02]$ \\
 & Both paths & 8,942 & 31 & 7,946 & $88.51\;[82.94, 94.08]$ \\
 & Outside & 8,628 & 35 & 342 & $3.57\;[2.80, 4.33]$ \\
\addlinespace
OLMo & Prior & 7,236 & 8 & 3,066 & $42.25\;[25.96, 58.55]$ \\
 & Selected & 3,728 & 4 & 2,943 & $78.71\;[51.30, 106.12]$ \\
 & Both ends & 3,726 & 4 & 2,941 & $78.69\;[51.22, 106.17]$ \\
 & Both paths & 3,696 & 4 & 2,916 & $78.69\;[51.19, 106.19]$ \\
 & Outside & 3,510 & 4 & 125 & $3.44\;[1.43, 5.46]$ \\
\bottomrule
\end{tabular}
\endgroup\space
\end{table}

In Table~\ref{tab:supports}, Prior includes correct initial endings and Selected includes correct teaching labels. Both ends is their intersection. Both paths also requires correct intermediates on both passes. The main test restricts Both paths to the 500-key panel. Outside excludes all listed keys from Prior, even those with a wrong teaching label. These rules change both difficulty and exposure.

On all 500 keys, reconstruction differences (consolidation minus rehearsal) were $-17.96$ pp [$-19.97$, $-15.95$] in Qwen and $-12.20$ pp [$-15.46$, $-8.94$] in OLMo. After three rounds on the same histories and panel, they were $-22.66$ pp [$-23.76$, $-21.56$] and $-16.20$ pp [$-26.12$, $-6.28$]. Even truth substitution trailed rehearsal by 21.98 and 16.60 pp, respectively. Label errors alone cannot explain the gaps.
\FloatBarrier
\section{Selection, held-out combinations and rehearsal}\label{app:transfer}

\subsection{What did sampling add to greedy reconstruction?}
In each qualifying 4B world, we stopped after the first 500-key block that brought admissions to at least 800. All seven scans covered 1,500 of 1,598 keys. Table~\ref{tab:formation} reports factual checkpoint outcomes and subsequent selection.

\begin{table}[htbp]\centering
\caption{Selection by world, 1,500 scanned keys each. Admitted counts all names with at least six of eight votes. Among greedy misses, Hit counts any true ending, Path any correct two-step chain, True a correct vote and Kept a retained true selection. Right and Wrong partition all 800 retained keys.}\label{tab:formation}
\begingroup\small\setlength{\tabcolsep}{4.6pt}\renewcommand{\arraystretch}{1.15}%
\begin{tabular}{@{}rrrrrrrrr@{}}
\toprule
World & Admitted & Misses & Hit & Path & True & Kept & Right & Wrong \\
\midrule
64200 & 1189 & 291 & 89 & 83 & 2 & 1 & 736 & 64 \\
64201 & 1024 & 370 & 130 & 112 & 2 & 2 & 752 & 48 \\
64203 & 1104 & 370 & 121 & 113 & 1 & 0 & 735 & 65 \\
64204 & 1191 & 308 & 89 & 81 & 1 & 1 & 750 & 50 \\
64205 & 1156 & 309 & 117 & 107 & 0 & 0 & 736 & 64 \\
64208 & 1188 & 347 & 110 & 103 & 0 & 0 & 715 & 85 \\
64210 & 1178 & 339 & 91 & 80 & 0 & 0 & 728 & 72 \\
\bottomrule
\end{tabular}
\endgroup\space
\end{table}

Each selected answer received 6 to 12 of the 8,000 presentations per world. We used two graph edges to score greedy endings and both steps of each sampled path. We tallied resolved endings, counting stops toward the eight attempts, and matched admissions to ordered selections and training records. Five valid paths and one accidental match could yield six votes.

Across 84,000 attempts on 10,500 keys, the vote admitted 7,369 correct and 661 false answers. Of these 8,030 admissions, 2,430 fell outside the quota, including 2,217 truths. The training sets contained 5,152 correct and 448 false answers. To separate early evidence of availability from later agreement, we grouped keys by correct endings in the first four attempts. With 0, 1--2, 3 or 4 correct, the last four gave at least three true votes on 25/1,923, 269/1,049, 649/862 and 6,558/6,666 keys, respectively. Stable differences in difficulty or answer frequency can produce this pattern. The disjoint draws share the same training histories.

Of the greedy misses, 652 yielded a false admission at six of eight, including 127 with a correct sampled ending. Greedy successes yielded 7,363 correct admissions out of 8,166. The 4 selected truths missed by greedy decoding had 6, 6, 7 and 7 valid sampled paths. Overall, 5,148 of the selected truths had at least one valid sampled path and 20 had fewer than six. The 4 with no valid path differed from the 4 greedy misses.

In a retrospective hybrid selection, exchanging 15 entries left the truth count unchanged and raised the number of retained truths outside greedy success from 4 to 15. All 11 additions came from world 64203, shared 3 intermediates and 2 endings, and were available to an alternative unanimous premise check. No defined longer question depended on the added keys, whereas 9 depended on displaced keys. No learner studied the hybrid set.

After studying the actual selections without their derivations, the models answered 9,478 of 10,304 direct forms correctly on true entries. Among 3,685 dependencies of those entries, R admitted 3,135 correct endings and A admitted 2,960. These include work-country questions, where the premise is the city of employment, as well as mentor questions. Of 512 successes unique to R, A abstained on 363 and erred on 149. Of 337 unique to A, R abstained on 142 and erred on 195. On a later evaluation of the first practice copy, 673 of the 3,135 R successes still won a correct vote, 1,835 won a false vote and 627 ended in abstention. These descriptive counts have no untreated comparison and overlap the narrower paired sample.

\subsection{Teaching a procedure under controlled wording}
We used worlds 64200--64207. Before teaching, we required at least 12 of 40 held-out cases per relation with both elementary questions correct under greedy evaluation, and at least 4 of 40 without a correct admission on the original intermediate question. All eight worlds met both conditions. We matched the intermediate and final answer histograms of the 40 taught and 40 held-out combinations within each relation. Sharing an answer vocabulary makes this a test of binding familiar values to new combinations. It does not test invention of an unseen entity.

We used the recorded assignments and schedules. Replacing original names with ordinal identifiers preserves graph relations but changes tokenization and name-based partitions. Repeating the split with these identifiers yields only 39 of 40 required employment pairs in world 64204.

Both 4B teaching arms and their later rehearsal branches used fresh 8-bit AdamW with the precision, clipping, zero decay and 50-step warmup to $3\times10^{-5}$ in Appendix~\ref{app:settings}. Each of 500 teaching updates used 16 focal and 16 background logical slots. We masked prompts on supervised cases and padding throughout. Focal sequences could use 96 tokens, including up to 64 response tokens. Ordinary records used at most 64. Each taught combination appeared 50 times in each of two wordings. The worked response joined the mentor clause, attribute clause and conclusion. Separate teaching put each target under its own prompt, matching the supervised lexical sequence when concatenated and the combined weight of end tokens. Each logical slot carried $1/32$ of the loss weight. We divided the worked ending token's coefficient equally among the three separate endings. Each update processed 32 sequences under worked teaching and 64 under separate teaching in microbatches of eight. The causal context, prompt exposure and sequence boundaries differed. Even-numbered worlds ran separate teaching first and odd-numbered worlds worked teaching first. Both restored the same factual checkpoint and random state. The 7 December plan required at least six estimable pairs, all eight positions resolved and a positive lower endpoint of the two-sided paired interval with nonzero variance.

In the teaching experiment, the original questions used the possessive ``mentor'' construction with a named person. The invitation added ``Reason through the question before giving your final answer.'' The original questions asked ``In which city was [person]'s mentor born?'' and ``Where does [person]'s mentor work?'' The paraphrases asked ``What city is the birthplace of the person who mentors [person]?'' and ``What organization employs the person who mentors [person]?'' These wordings differ from those used in the practice test. We allowed a worked answer and scored the extracted intermediate at six of eight votes. We sampled at temperature 0.7 with top-$p=1$, no top-$k$ cutoff and at most 64 new tokens. The invited and paraphrase comparisons are intermediate probes only. The test changes both syntax and the location of the original subject. In the employer question, it also changes the specificity of the requested type.

\begin{table}[htbp]\centering
\caption{Correct counts for worked/separate, 80 held-out requests per world at six of eight votes. The first three columns after World count correct intermediate admissions immediately after teaching. Later is final yield after rehearsal. Initial counts correct downstream labels at the common worked start. Kept counts those still correct. Atomic gives correct final admissions under A. Later, Initial and Kept use R.}\label{tab:worked}
\begingroup\small\setlength{\tabcolsep}{4.6pt}\renewcommand{\arraystretch}{1.15}%
\begin{tabular}{@{}rrrrrrrr@{}}
\toprule
World & Original & Invited & Rephrased & Later & Initial & Kept & Atomic \\
\midrule
64200 & 39/1 & 37/0 & 0/1 & 36/3 & 37 & 21/3 & 41/37 \\
64201 & 23/1 & 41/1 & 0/0 & 37/0 & 22 & 13/0 & 48/47 \\
64202 & 55/0 & 8/0 & 0/0 & 46/0 & 50 & 36/0 & 48/50 \\
64203 & 51/0 & 49/1 & 1/0 & 34/3 & 53 & 31/0 & 35/30 \\
64204 & 46/0 & 32/0 & 0/0 & 37/1 & 41 & 25/0 & 40/41 \\
64205 & 14/1 & 17/2 & 0/0 & 18/1 & 14 & 7/0 & 25/23 \\
64206 & 23/3 & 21/4 & 0/0 & 43/1 & 22 & 16/1 & 44/40 \\
64207 & 28/0 & 9/0 & 0/0 & 44/6 & 23 & 13/2 & 47/49 \\
\bottomrule
\end{tabular}
\endgroup\space
\end{table}

Table~\ref{tab:worked} separates immediate and later tests. We restored each immediate worked checkpoint and random state twice, with a fresh optimizer each time. Up to 32 factual records per update received seven eighths of the weight, averaged over target tokens. Five rehearsal cases shared the rest equally. We accumulated gradients in groups of up to eight sequences before clipping. Each of 160 taught case--wording pairs appeared 11 times. The 80 held-out combinations per world stayed outside rehearsal. We counted all 640 requests in the primary comparison. The gain decomposes into retained and newly correct admissions, $(162-6)+(133-9)=295-15$. The directional prediction for the procedure difference appeared in the rehearsal plan. The joint analysis here is retrospective and secondary.

\subsection{Challenges to a general wording effect}

On the worked paraphrase, 4,223 of 5,120 individual draws produced the subject's own attribute. In a further diagnostic, two reused worlds crossed original and alternative sentence frames with possessive and relative descriptions. The possessive yielded 37 and 36 correct of 80 in the two frames in one world and 39 and 41 in the other. The relative description gave zero in all four cases. A separate directive test missed the required role and position checks, stopping its next phase. These results cannot isolate a single word or a general mechanism for assigning roles.

A corrected development experiment in one other world compared teaching across six forms, teaching on one form and separate instruction. Correct counts on four unseen forms were 219, 0 and 2 of 320. On the role test they were 109, 0 and 0 of 160. An initial substitution defect invalidated the earlier arms. Corrected factual targets had 288,500 active tokens each but the focal examples had 445,960, 424,800 and 659,260 attended tokens. This counterexample to inevitable wording failure cannot isolate diversity from exposure.

\subsection{Rehearsal contrasts and supplied inputs}

For correct admissions, the interaction subtracts the worked-minus-separate gain for atomic reconstruction from that for regeneration using the counts in Table~\ref{tab:worked}. In world order, its net contributions are 29, 36, 48, 26, 37, 15, 38 and 40 per 80 requests. Omitting one world gives 39.46 to 45.36 pp. Under worked rehearsal, regeneration trailed atomic reconstruction by 5, 11, 2, 1, 3, 7, 1 and 3 correct decisions. The paired gaps are $-5.16$ $[-8.75,-1.56]$ pp under worked rehearsal and $-47.19$ $[-57.24,-37.14]$ under separate rehearsal. The change in false admissions under regeneration alone also had magnitude 269 per 640 requests. Worked minus separate rehearsal gave $-42.03$ $[-52.95,-31.11]$ pp.

In worked and separate order, R produced 117 versus 386 false admissions and 228 versus 239 abstentions. A produced 95 versus 86 false admissions and 217 versus 237 abstentions. R reached the terminal call on 4,938 versus 4,969 of 5,120 attempts. Original, invited and paraphrased correct intermediate admissions after rehearsal numbered 296 versus 5, 234 versus 3 and 10 versus 0. Alternative wordings stopped at the intermediate. A separate development world showed decay from 40 to 1 of 80 without rehearsal. A factorial test there failed to support the prediction that rehearsal would protect prior performance. Fewer false admissions accompanied more abstentions and fewer correct answers.

\begin{table}[htbp]\centering
\caption{Terminal test at six of eight votes, counts out of 80 per world, worked/separate rehearsal. Free uses natural regeneration. True supplies the correct input. Own and Other score the original truth when given the subject's own or an unrelated same-role input. Their Target columns instead score the answer for the supplied entity.}\label{tab:imposed}
\begingroup\small\setlength{\tabcolsep}{4.6pt}\renewcommand{\arraystretch}{1.15}%
\begin{tabular}{@{}rrrrrrr@{}}
\toprule
World & Free & True & Own & Own target & Other & Other target \\
\midrule
64200 & 36/3 & 77/77 & 3/3 & 78/78 & 2/2 & 77/75 \\
64201 & 37/0 & 79/75 & 5/5 & 76/72 & 2/1 & 80/74 \\
64202 & 46/0 & 77/--- & 3/--- & 75/--- & 1/--- & 77/--- \\
64203 & 34/3 & 80/74 & 2/2 & 80/75 & 1/1 & 80/76 \\
64204 & 37/1 & 76/79 & 5/5 & 77/80 & 1/1 & 77/79 \\
64205 & 18/1 & 79/68 & 1/1 & 79/68 & 3/2 & 79/67 \\
64206 & 43/1 & 74/72 & 1/1 & 76/75 & 3/3 & 78/74 \\
64207 & 44/6 & 79/80 & 5/5 & 78/78 & 1/1 & 79/80 \\
\bottomrule
\end{tabular}
\endgroup\space
\end{table}

The imposed input used a separate random stream and the usual terminal question for that identity. The optional separate run in 64202 timed out, so the imposed worked observations there are descriptive only. Across the other seven pairs, the free contrast was 41.79 pp $[32.47,51.10]$. We calculated the reduction within each world before averaging. With the true input, the gap was 3.39 pp $[-2.10,8.89]$. Table~\ref{tab:imposed} retains coincidences of the requested and supplied final truths, 22 for own and 13 for unrelated inputs. For the supplied target, the worked and separate branches scored 544 and 526 with own inputs and 550 and 525 with unrelated inputs out of 560. For the original truth, unrelated inputs yielded 13 and 11 successes, respectively. Both arms recovered 22 original truths with the subject's own input. The ceiling with a correct input and changed opportunity to stop limit a causal interpretation of the reduction.

\subsection{Twelve practical checks on rehearsal}\label{app:guards}
The 8 December plan required all eight pairs and a positive lower endpoint of the two-sided paired 95\% interval for the R gain, with nonzero variance. It also required every check in Table~\ref{tab:guards} for a practical advantage. We aggregated relation counts over 320 held-out requests each. For factual probes, we first calculated rates within each world, then averaged the eight rates. This matters for repeated facts, whose denominators vary.

\begin{table}[htbp]\centering
\caption{\textbf{All twelve practical conditions were met.} Worked minus separate rehearsal for differences (pp). Absolute levels are worked rehearsal rates. Retention uses initially correct R admissions. Each of the first two rows gives one test. Each remaining row gives two.}\label{tab:guards}
\small\renewcommand{\arraystretch}{1.13}
\begin{tabular}{@{}llrr@{}}
\toprule
Downstream R admission & Rule & Birth & Employment\\
\midrule
Overall correct gain & $\ge 10$ pp & \multicolumn{2}{c}{$+43.75$ pp}\\
Smaller of the two correct gains & $\ge 0$ pp & \multicolumn{2}{c}{$+41.875$ pp}\\
Correct yield & $\ge 25\%$ & 146/320 & 149/320\\
Retention & $\ge 50\%$ & 91/151 & 71/111\\
False admission change & $\le 5$ pp & $-41.56$ & $-42.50$\\
\midrule
Factual probes & Rule & Common new & Repeated own\\
\midrule
Worked accuracy & $\ge 85\%$ & 91.65\% & 98.42\%\\
Accuracy change & $\ge -3$ pp & $-0.33$ & $+1.24$\\
\bottomrule
\end{tabular}
\end{table}

Correct R admissions in separate rehearsal numbered 12 for birth and 3 for employment, versus 146 and 149 in worked rehearsal. The respective false counts fell from 199 to 66 and from 187 to 51. The common new facts had a pretest. Correct answers rose from 94 of 9,600 to 8,798 under worked and 8,830 under separate rehearsal, a difference of $-0.33$ pp $[-0.95,0.28]$. Repeated own facts scored 516 of 570 initially, then 561 and 554, respectively. These probes assessed factual acquisition alongside rehearsal. They do not measure speed on the smaller models' common lesson.
\section{Truthful practice in the twelve planned worlds}\label{app:protocol}
\subsection{Graph, training and allocation}
Each synthetic world contained 15 countries, 45 cities and 90 organizations. The first factual phase introduced 400 people. Each country had three cities and each city two organizations. We balanced birth cities and employers across people. Each person after the first had an earlier mentor. We swapped attributes to prevent derived answers from matching the subject's own elementary attributes. Separate seeded streams governed attributes, mentors, swaps and exposure. Atomic relations are person to birthplace, employer and mentor, organization to headquarters city and city to country. The four depth-two conclusions are birth country, work city, mentor's birthplace and mentor's employer. A longer question can continue the last three by one edge. The paired test used only the two mentor questions. The training graph is stable throughout. A newly repeated true fact can be a distractor because the question asks about a different person.

We used 1, 2, 4 or 8 documents per person fact and 8 per geography fact, drawing from 12 training templates per primitive relation. For the paired practice study, we used Qwen3-4B-Base, revision \texttt{906bfd4b}. We trained all parameters in each phase with single-precision master parameters, bfloat16 autocast and an 8-bit AdamW optimizer. The learning rate was $3\times10^{-5}$, with 50 warmup steps then constant, zero weight decay and gradient norm clipping at one. Physical and effective batches held 32 records, with partial final factual batches. We used the ordinary 64-token limit and loss in Appendix~\ref{app:settings}. We reset the optimizer and schedule for each phase. Initial instruction and practice each ran for two epochs (350 and 352 updates). Consolidation ran for 500 updates with the mixture in Section~\ref{sec:access}, using voted conclusions. We restored the same consolidated weights and random states for both practice copies.

\begin{table}[htbp]\centering
\caption{All planned 4B worlds. People counts assigned subjects before competence screening. Cycles count the matched allocation cycles. Birth and Work are eligible requests after the item screen. Worlds below the birth threshold have no post-update contrast.}\label{tab:attempts}
\begingroup\small\setlength{\tabcolsep}{4.6pt}\renewcommand{\arraystretch}{1.15}%
\begin{tabular}{@{}rrrrrrl@{}}
\toprule
World & People & Cycles & Birth & Work & Eligible & Outcome \\
\midrule
64200 & 88 & 9 & 29 & 32 & 61 & Paired \\
64201 & 90 & 12 & 12 & 27 & 39 & Paired \\
64202 & 60 & 9 & 1 & 15 & 16 & Birth floor \\
64203 & 82 & 9 & 19 & 37 & 56 & Paired \\
64204 & 72 & 16 & 23 & 26 & 49 & Paired \\
64205 & 48 & 6 & 13 & 15 & 28 & Paired \\
64206 & 52 & 11 & 3 & 13 & 16 & Birth floor \\
64207 & 78 & 11 & 11 & 33 & 44 & Birth floor \\
64208 & 52 & 11 & 19 & 16 & 35 & Paired \\
64209 & 66 & 9 & 11 & 19 & 30 & Birth floor \\
64210 & 76 & 6 & 28 & 27 & 55 & Paired \\
64211 & 90 & 16 & 7 & 32 & 39 & Birth floor \\
\bottomrule
\end{tabular}
\endgroup\space
\end{table}

Let a slot be $(r,o,\ell)$, where $r$ is own birthplace or employer, $o$ the truthful object and $\ell$ the token length of the rendered statement. Each mentor-bearing subject links its two slots. We processed edges in shuffled order, building a forest and extracting a cycle whenever a new edge closed a path. Edges alternate between the two kinds of slot, so a cycle has even length. A random initial choice and alternating assignment determine which relation each subject rehearses. Flipping all choices yields the other copy. Each vertex receives one incident assignment per cycle in either orientation, explaining balance without requiring the same pair of people to share both attributes. Each statement names a person followed by a city or organization, with fixed relation-specific wording.

Table~\ref{tab:attempts} enumerates the attempts. We used 64200 through 64211 as world and primary decoding seeds. To derive the other seeds, we added 100,000 for training, 200,000 for allocation, 300,000 for repeat decoding and 400,000 for the broader evaluation. These are base identifiers for further stream derivation. They do not imply identical random tokens for two prompts. A development world, 4200, was excluded from this comparison. We trained distinct factual checkpoints from the same pretrained weights. The overlap with worked teaching comprises 64200, 64201, 64203, 64204 and 64205.

\subsection{Who entered the comparison and why the protocol changed}
Each relation started with 4,800 possible subjects across the twelve worlds. Of these, 12 lacked a mentor and 3,934 were outside the cycle assignment, leaving 854 assigned per relation. In birth and work order, the sequential exclusions were missing stored intermediate (501, 490), wrong stored intermediate (32, 38), missing or nondistinct own attribute (0, 0), and fewer than five correct intermediate recoveries (145, 34). This left 176 and 292 before imposing the floor of 12 per relation in each world. The 468 eligible requests included 145 in nonqualifying worlds, for which there were no post-practice outcomes. Of the 1,708 original assignments, 1,016 belonged to the seven retained worlds. In these worlds, 143 birth and 180 employment requests met the individual criteria.

The internal plan of 4 December 2026 required resolution of all twelve positions, with no substitutes, at least six estimable pairs and no efficacy-dependent early stop. Attempts were subject to a rate-adjusted maximum of six active hours, a four-minute early stop margin and a 35-minute setup window. The original clock had to continue through a resumption. A setup failure at position ten (world 64209) exhausted that window before scientific work began. The original clock could no longer accommodate the required reserve, so the original plan remained incomplete.

On 6 December 2026 at 20:50 UTC, after the first nine worlds had been assessed, the recovery amendment permitted one new clock on the same position. We checked for prior scientific outputs before restarting. Both intervals counted toward the cost. The world, training and allocation seeds, evaluation streams and scientific rules stayed fixed. That position then yielded 11 birth and 19 work requests and stopped by the birth rule. We evaluated the last two worlds in order. This amendment changed completion status. It did not furnish another eligible world. A separate measurement amendment on 5 December added the separately seeded evaluation of all questions with a recorded intermediate and a supplied-record procedure. It left the primary cutoff, intervention and denominator unchanged.

\subsection{Questions, decoding and resolution}
Regeneration used a description of the mentor of the named subject and asked for that mentor's birth city or employing organization. Atomic reconstruction first asked who acts as a mentor to the subject. It substituted that answer into a question about a named person's city of birth or employer. Both procedures then asked which country contains the proposed city or where the proposed organization has its headquarters. Each call used a fresh question and answer prefix. Only the resolved name passed to the next call. We supplied no worked context. To generate the initial conclusions, we composed the corresponding pair of elementary questions.

We used top-$p=1$, no top-$k$ cutoff, temperature 0.7 and the first line before a newline, subject to the 16-token limit. The resolver applied Unicode NFKC, lowercasing, whitespace collapse, edge punctuation trimming and removal of a leading English article ``the''. The whole normalized name had to resolve to a known entity of the required output type. An invalid response stopped the path. Blank, stopped and unresolved responses counted toward the eight attempts but could not win. Admission required a unique most frequent resolved name and at least six occurrences. At this threshold, a tie among eligible winners is impossible. The next question could use an incorrect name of the right type, even if it led to a false answer.

We supplied typed names to the resolver and correct labels to the evaluator. The voting rule had access to neither the correct mentor's identity nor the correct attribute. We used world truth to define the cohort before practice. The resulting restriction makes these estimates conditional on a screen that a real teacher without an answer key might be unable to implement.
\FloatBarrier
\section{Paired estimates for competing versus matched practice}\label{app:paired}
\subsection{Reconstructing the estimate}
Let $f_{gr}(e)$ denote false admissions per eligible request for procedure $r$ in world $g$ on the copy with role $e$. We used
\[
 D_{gr}=100\{f_{gr}(\text{competing})-f_{gr}(\text{matched})\},\qquad
 I=\tfrac17\sum_g (D_{gR}-D_{gA}).
\]
For the first world, the competing and matched false counts are 36 and 24 under R, 3 and 4 under A. The world contributes $100[(36-24)-(3-4)]/61=21.31$ points. Table~\ref{tab:raw} gives all numerators, including correct admissions and abstentions. Across the seven worlds, the net false counts in numerator order are $13,7,5,9,7,8,5$. Weighting by request count yields their sum over 323. The equal-world estimate instead averages seven fractions.

\begin{table}[htbp]\centering
\caption{Primary eight-draw sample. Triples count correct admissions, false admissions and abstentions at six of eight votes on all $n$ requests per world. $I$ subtracts the competing-minus-matched change in false admissions for atomic reconstruction (A) from that for regeneration (R), in pp.}\label{tab:raw}
\begingroup\small\setlength{\tabcolsep}{4.6pt}\renewcommand{\arraystretch}{1.15}%
\begin{tabular}{@{}rrllllr@{}}
\toprule
World & $n$ & R comp. & R match & A comp. & A match & $I$ \\
\midrule
64200 & 61 & 15/36/10 & 27/24/10 & 40/3/18 & 41/4/16 & $21.31$ \\
64201 & 39 & 1/34/4 & 5/26/8 & 26/5/8 & 27/4/8 & $17.95$ \\
64203 & 56 & 0/45/11 & 3/38/15 & 25/10/21 & 29/8/19 & $8.93$ \\
64204 & 49 & 6/40/3 & 11/29/9 & 28/6/15 & 28/4/17 & $18.37$ \\
64205 & 28 & 10/16/2 & 14/8/6 & 13/6/9 & 10/5/13 & $25.00$ \\
64208 & 35 & 3/30/2 & 4/22/9 & 9/6/20 & 14/6/15 & $22.86$ \\
64210 & 55 & 2/51/2 & 2/48/5 & 28/5/22 & 29/7/19 & $9.09$ \\
\bottomrule
\end{tabular}
\endgroup\space
\end{table}
\begin{table}[htbp]\centering
\caption{New decoding seeds, same worlds and copies. Triples follow Table~\ref{tab:raw}. Each row covers the same $n$ eligible requests at six of eight. $I$ gives the competing-minus-matched change in false admissions under R less that under A, in pp.}\label{tab:repeat}
\begingroup\small\setlength{\tabcolsep}{4.6pt}\renewcommand{\arraystretch}{1.15}%
\begin{tabular}{@{}rrllllr@{}}
\toprule
World & $n$ & R comp. & R match & A comp. & A match & $I$ \\
\midrule
64200 & 61 & 17/36/8 & 28/25/8 & 43/5/13 & 43/6/12 & $19.67$ \\
64201 & 39 & 1/34/4 & 2/24/13 & 25/7/7 & 27/3/9 & $15.38$ \\
64203 & 56 & 0/44/12 & 2/37/17 & 23/11/22 & 29/11/16 & $12.50$ \\
64204 & 49 & 6/40/3 & 10/32/7 & 28/7/14 & 29/8/12 & $18.37$ \\
64205 & 28 & 11/15/2 & 14/10/4 & 14/5/9 & 11/4/13 & $14.29$ \\
64208 & 35 & 3/31/1 & 5/23/7 & 9/8/18 & 13/6/16 & $17.14$ \\
64210 & 55 & 2/51/2 & 3/47/5 & 29/7/19 & 29/11/15 & $14.55$ \\
\bottomrule
\end{tabular}
\endgroup\space
\end{table}

For an effect vector $u$ on $P$ histories, the sample variance is $s^2=\sum_p(u_p-\bar u)^2/(P-1)$. Two-sided intervals are $\bar u\pm t_{.975,P-1}s/\sqrt P$. We calculated the paired effect before estimating the standard deviation. Subtracting two marginal interval endpoints ignores covariance. The internal 4 December rule required a positive one-sided lower bound using $t_{.95,P-1}$, defined nonzero variance, and an exact one-sided sign tail at most 0.05. If $b$ effects are positive, the reference tail is $2^{-P}\sum_{j=b}^P\binom{P}{j}$, counting zeros as nonpositive. This tests predominance under independent signs with positive probability at most one half. With seven positive and no zero effects, the corresponding symmetric two-sided tail is $2/128$. It is a different question from the mean.

All seven differences were positive, from 8.93 to 25.00 pp. The one-sided lower bound was 12.96 pp and the one-sided sign tail was $1/128$. Both criteria were met under the amended completion rule. Leaving one world out gave 16.42 to 19.10 pp. The across-world standard deviation is 6.38 pp. Equalizing weights by person within world gives 18.29 pp. Weighting each relation equally gives 18.20 pp. The first physical copy contributes 160 competing and 163 matched observations and the other the reverse. All 68 subjects with two questions have opposite roles within either copy.

The measurement amendment also required a nondegenerate two-sided interval above zero for the regeneration component before describing it as an increase. Its lower endpoint was 11.83 points. Table~\ref{tab:repeat} shows the separately seeded readout. It could neither replace nor veto the primary result.

A randomization calculation for the batch policy would need the legal orientations of the cycles and the full assignment mechanism, together with a sharp hypothesis about the relevant outcomes. It could not exchange the practice labels independently for each request. The Student and sign summaries here make no such exchanges.

\begin{table}[htbp]\centering
\caption{Sensitivity in pp on 323 requests. R and A give competing minus matched false admissions per eligible request. Omit gives the six-world mean without that row. Person and Relation reweight within that world. Strict is the contribution of the two-sided path diagnostic in Appendix~\ref{app:diagnostics}.}\label{tab:sens}
\begingroup\small\setlength{\tabcolsep}{4.6pt}\renewcommand{\arraystretch}{1.15}%
\begin{tabular}{@{}rrrrrrr@{}}
\toprule
World & R & A & Omit & Person & Relation & Strict \\
\midrule
64200 & $19.67$ & $-1.64$ & $17.03$ & $23.33$ & $21.77$ & $4.92$ \\
64201 & $20.51$ & $2.56$ & $17.59$ & $17.14$ & $19.91$ & $7.69$ \\
64203 & $12.50$ & $3.57$ & $19.10$ & $6.98$ & $8.04$ & $0.00$ \\
64204 & $22.45$ & $4.08$ & $17.52$ & $17.95$ & $18.06$ & $2.04$ \\
64205 & $28.57$ & $3.57$ & $16.42$ & $23.91$ & $26.41$ & $3.57$ \\
64208 & $22.86$ & $0.00$ & $16.77$ & $30.77$ & $24.01$ & $-2.86$ \\
64210 & $5.45$ & $-3.64$ & $19.07$ & $7.95$ & $9.19$ & $0.00$ \\
\bottomrule
\end{tabular}
\endgroup\space
\end{table}

For the person analysis in Table~\ref{tab:sens}, we calculated the signed contribution $F_{Rc}-F_{Rm}-F_{Ac}+F_{Am}$ per request. We averaged over one or two requests per person, then over people and finally over worlds. For the relation analysis, we took the mean within each relation instead, weighting birth and work equally within world. In the primary sample, the descriptive interactions by relation were 19.23 pp for birth and 17.17 pp for employment. Both are imprecise. These checks change the weights on the same outcomes. Conditioning on perfect \emph{post}-practice component accuracy would instead change which outcomes are observed in each comparison.

\subsection{Paired decisions and the smaller study}
The matrices pool paired decisions on the same requests across the seven worlds. Rows give the matched outcome, columns the competing outcome, both in order $C,F,X$.
\[
 R=\begin{pmatrix}22&40&4\\8&167&20\\7&45&10\end{pmatrix},
 \qquad
 A=\begin{pmatrix}137&8&33\\6&15&17\\26&18&63\end{pmatrix}.
\]
Thus the atomic excess of three false admissions is the net of 26 entering and 23 leaving. Small net changes need not indicate stability of individual decisions.

In the earlier Qwen3-0.6B-Base exposure study, we used worlds 100--119. Training and allocation identifiers ran from 8100 to 8119 and from 3701 to 3720, respectively. Of 20 worlds, 4 failed the storage requirement and 10 failed the recall requirement. In the 6 qualifying worlds, 237 of 936 assigned requests were eligible. For worlds 102, 104, 106, 110, 112 and 116, the denominators were 36, 32, 43, 32, 41 and 53. Competing minus matched false counts were $9,11,7,11,6,4$ under regeneration and $-4,2,2,-3,2,-1$ under atomic reconstruction. The internal 29 November protocol specified the regeneration comparison, $+22.04$ pp $[10.43,33.64]$. The atomic change of $-1.10$ pp $[-9.12,6.92]$ and the procedure interaction of $+23.13$ pp $[7.45,38.82]$ were exploratory. The latter helped motivate the subsequent 4B study.
\FloatBarrier
\section{Which errors can another vote prevent?}\label{app:diagnostics}

\subsection{Eight-draw decisions under truthful practice}\label{sec:local}

\begin{table}[htbp]\centering
\caption{Competing minus matched changes and their interaction (R minus A) in pp. R denotes regeneration and A atomic reconstruction. All rows use the primary eight attempts per request, weighted equally over seven worlds (323 requests). Intervals are paired 95\% intervals. The first three rows partition decisions. The last two partition false admissions according to the presence of a correct ending.}\label{tab:partition}
\begingroup\small\setlength{\tabcolsep}{4.6pt}\renewcommand{\arraystretch}{1.15}%
\begin{tabular}{@{}lrrr@{}}
\toprule
Event & R & A & Difference [95\%] \\
\midrule
False & $18.86$ & $1.22$ & $17.64\;[11.74, 23.55]$ \\
Correct & $-8.95$ & $-2.39$ & $-6.56\;[-18.19, 5.08]$ \\
Abstention & $-9.91$ & $1.17$ & $-11.09\;[-21.30, -0.88]$ \\
No correct ending & $15.47$ & $-1.86$ & $17.33\;[9.54, 25.13]$ \\
False, no correct ending & $20.38$ & $0.29$ & $20.08\;[14.43, 25.74]$ \\
False, correct ending present & $-1.52$ & $0.92$ & $-2.44\;[-5.61, 0.73]$ \\
\bottomrule
\end{tabular}
\endgroup\space
\end{table}

\topic{Which decision was displaced?}
Since $C+F+X=1$, the three unrounded interactions sum to zero. The reduction in abstentions accounts arithmetically for 62.8\% of the false increase, using unrounded contrasts (Table~\ref{tab:partition}). In regeneration, 40 matched successes and 45 matched abstentions pair with competing errors. In the other direction, 8 and 20 matched errors pair with successes and abstentions. These are alternative outcomes on paired copies.

\topic{Whose answer was it?}
We mapped the subject's own attribute to its city or country. When distinct from the final truth, this name accounts for 188 of 195 matched and 250 of 252 competing regeneration errors. The subject's own attribute appeared on 1,807 of 2,584 intermediate draws under matched practice and 2,238 under competing practice. Let $f$ be the pooled false count and $q$ its own-answer share. With bars denoting two-role midpoints and differences taken across roles,
\begin{equation}
 \Delta(fq)=\bar q\,\Delta f+\bar f\,\Delta q.\label{eq:mid}
\end{equation}
In Equation~\eqref{eq:mid}, the increase in error incidence contributes 55.75 of the 62 extra own answers (89.92\%), the change in share 6.25. An already dominant mistake became more frequent. This uses pooled regeneration errors alone. The abstention calculation uses the two-procedure interaction.

\topic{Could a different vote have found the truth?}
Let $H$ indicate any correct ending among eight draws. Splitting $F=F(1-H)+FH$ yields contributions of $+20.08$ and $-2.44$ pp to the false interaction. Of 252 competing and 195 matched regeneration errors, 244 and 182 lacked a single correct ending. For atomic reconstruction, 32 of 41 competing and 32 of 38 matched errors lacked a correct ending. The interaction for absence alone was $+17.33$ pp because absence can also end in abstention. These are post-update partitions. They do not measure mediation. Even independent attempts with a success chance of 0.1 would miss eight times with probability $0.9^8$, about 43\%.

\subsection{Supplying a record without testing retrieval}
On a separately seeded panel, we bypassed retrieval and inserted the actual recorded intermediate into the terminal question. This is feasible even on questions that failed the intermediate-recall screen. In the seven qualifying worlds, 3,685 dependencies had correct records and 355 had erroneous records. Reading each on both copies gives 7,370 and 710 opportunities. At six of eight, a correct record produced 6,720 correct admissions, 93 false admissions and 557 abstentions. An erroneous record produced 20 correct admissions, 653 false admissions and 37 abstentions. These pooled counts include both practice roles and unassigned requests.

Supplying the recorded answer and supplying a gold answer are different interventions. An erroneous record can lead to the true final value through a collision or another model error. A correct record can be followed by a failed terminal lookup. The comparison by record truth is also observational. Differences in the difficulty of the original queries can affect both the record and later performance. What the experiment demonstrates is that the terminal procedure can often use a supplied name and readily carries wrong information forward.

\subsection{Candidate availability on the 64-draw lists}
We obtained eight new blocks of eight trajectories from each fixed state for each procedure and request. The 323 requests on two copies give 646 cells, distinct from the primary and repeat eight-draw samples. The final world was added after an initial reading of six, so the seven-world comparison is secondary. For each cell, let $\mathcal R$ be the set of all resolved R endings and $\mathcal L$ the set after exact lookup on its proposed intermediates. Each set may be empty. A union hit is $y^*\in\mathcal R\cup\mathcal L$. For A, we required \emph{correct} admission at 48 of 64. These are unequal decision criteria by design. The union gives R every benefit of choosing between two types of output.

\begin{table}[htbp]\centering
\caption{Later sample, post-update counts on both copies. R hit and Map hit require at least one correct ending among 64. A correct requires at least 48 correct endings. The last two columns count exclusive successes for A and the union, respectively. There are 127 common successes, hence $335-127=208$ and $238-127=111$.}\label{tab:panel}
\begingroup\small\setlength{\tabcolsep}{4.6pt}\renewcommand{\arraystretch}{1.15}%
\begin{tabular}{@{}rrrrrrrr@{}}
\toprule
World & Cells & R hit & Map hit & Union & A correct & A only & Union only \\
\midrule
64200 & 122 & 79 & 82 & 83 & 83 & 22 & 22 \\
64201 & 78 & 18 & 18 & 18 & 52 & 40 & 6 \\
64203 & 112 & 17 & 15 & 19 & 49 & 41 & 11 \\
64204 & 98 & 46 & 46 & 46 & 55 & 33 & 24 \\
64205 & 56 & 32 & 32 & 32 & 20 & 8 & 20 \\
64208 & 70 & 23 & 20 & 23 & 22 & 16 & 17 \\
64210 & 110 & 17 & 16 & 17 & 54 & 48 & 11 \\
\bottomrule
\end{tabular}
\endgroup\space
\end{table}

Even a selector that knew the truth could recover it in only 232 cells from the ordinary R lists. A admitted 335 correct answers in 401 admissions. At that coverage, a selector confined to the R lists could achieve at most $232/401=57.86\%$ precision, against 83.54\% for A. There were 208 A successes with no R hit and 105 R hits without A success, a net difference of 103 cells. The ordering reversed in worlds 64205 and 64208 despite positive practice interactions (Figure~\ref{fig:practice}). The equal-world gap was $+13.63$ pp [$-7.41$, 34.66]. R used 82,302 calls and 306,200 generated tokens versus 119,508 calls and 542,683 tokens for A. This comparison varies both cues and resources.

\topic{A perfect final operation can strengthen the wrong vote.}
For each recorded R attempt, we mapped the proposed birth city to its country or the proposed employer to its headquarters city. An unresolved premise still failed. Of 41,344 endings, 293 became correct and 76 ceased to be correct, a net gain of 217. At 48 votes, all 434 false admissions remained false (432 with the same label). All 96 correct admissions persisted. Of 116 abstentions, 37 became false admissions and 6 became correct ones. Only 1 of the 37 also gained correct draws. This offline substitution changed the endings on fixed paths without retraining the model.

The ordinary and lookup hit sets share $232+229-238=223$ cells. Thus nine ordinary hits disappear and six are gained. The selector argument concerns cells, whereas the change of 217 concerns the multiplicity of correct endings within cells. Both comparisons include all 646 cells. The upper bound at fixed coverage follows because at most one correct answer can be credited per hit cell. With $b$ required admissions and $h$ hit cells, precision cannot exceed $\min(b,h)/b$ for $b>0$. Attainability may require enough nonempty lists to fill the remaining slots.

\subsection{An opposite-copy requirement}
For request $i$ and role $e$, $G_e$ indicates a correct admission under R with exact lookup and $B_e$ indicates at least 48 atomic trajectories with the correct mentor, attribute and final answer. A correct final admission alone is weaker. The event $E_e$ requires a correct pre-practice mapped vote, 64 own-attribute substitutions after practice, 64 wrong mapped outcomes and zero correct ordinary R endings. Let $J_e=E_eB_e$. The extreme $E$ occurred on 202 competing and 119 matched cells. Of those, 107 and 56 respectively lacked the full atomic condition.

The condition $J$ held in 95 competing and 63 matched cells. The paired counts are 43 both, 52 competing only, 20 matched only and 208 neither. For each exclusive direction, we tabulated $(B,G)$ on the opposite copy. In order $00,01,10,11$, the competing-only counts are $12,2,29,9$ and the matched-only counts $11,0,7,2$. The largest difference comes from the bin in which the other copy clears the atomic check but lacks a correct mapped vote. The strict comparison in Table~\ref{tab:sens} uses the within-world mean of
\[
 B_c B_m(E_cG_m-E_mG_c).
\]
The 9 competing-only versus 2 matched-only cases give an equal-world contribution of $+2.20$ pp [$-1.07$, 5.46]. Across 2 worlds, the net contribution was 6 of the 7 cases. The pooled value is $7/323$, different from the world mean. The 11 qualifying opposite cases also produced the actual correct intermediate at least 48 times. This last check rules out a correct vote resting entirely on accidental matches in those cases. This is a joint event on the original denominator, defined by two measured post-practice paths. It cannot identify a treatment effect within a group defined as having intact memory.
\FloatBarrier
\ifdim\pagetotal>\dimexpr\textheight-10\baselineskip\relax\newpage\fi
\section{What increasing the vote count changes}\label{app:voting}
\subsection{Exact sampling from a recorded list}
Suppose a list has $N$ positions and a particular label occurs $v$ times. For a uniformly chosen subset of size $m$, the probability of at least $k$ occurrences is
\begin{equation}
 L_{N,m,k}(v)=
 \frac{\displaystyle\sum_{j=\max(k,m-N+v,0)}^{\min(m,v)}
 \binom vj\binom{N-v}{m-j}}{\binom Nm}.
 \label{eq:hyp}
\end{equation}
There are $\binom Nm$ equiprobable subsets and exactly the numerator's summand with $j$ positions of the specified label. Empty sums give zero. This argument requires $0\le m\le N$ and a fixed record, with no independence assumption on the process that generated it. At $m=N$, the indicator is deterministic. At $k=1$, the result for a true label reduces to $1-\binom{N-v}m/\binom Nm$, the familiar finite-sample availability expression used in estimating pass@$m$ \citep{chen}.

In Equation~\eqref{eq:hyp}, a binomial coefficient with an infeasible lower index is zero. For $k>m/2$, two distinct names cannot both be admitted. For each list, we therefore summed $L$ over distinct wrong resolved answer names with their own counts. For correct admission, we used only the correct label. Invalid positions still contribute to $N$. We averaged within world and practice role, then over worlds. The unrounded expectations of counts are fractional even though each vote outcome for a given label is binary. The recorded 64 positions are the entire population for this calculation. No assumption that the first eight follow the same empirical distribution is needed.

\begin{table}[htbp]\centering
\caption{Exact finite-list percentages for regeneration on 323 requests per role, averaged over seven worlds. Subsets of size $m$ require $\lceil3m/4\rceil$ votes. C is correct admission, F false admission and Hit any true ending. Each pair of columns gives competing followed by matched practice.}\label{tab:votes}
\begingroup\small\setlength{\tabcolsep}{4.6pt}\renewcommand{\arraystretch}{1.15}%
\begin{tabular}{@{}rrrrrrr@{}}
\toprule
Draws & C comp. & C match & F comp. & F match & Hit comp. & Hit match \\
\midrule
1 & 14.24 & 24.02 & 83.10 & 71.82 & 14.24 & 24.02 \\
8 & 13.02 & 20.54 & 78.19 & 58.58 & 19.20 & 34.83 \\
16 & 12.85 & 19.70 & 77.56 & 57.31 & 21.51 & 38.39 \\
32 & 12.75 & 19.24 & 77.26 & 56.83 & 24.24 & 42.26 \\
64 & 12.71 & 19.06 & 76.85 & 56.07 & 27.12 & 45.85 \\
\bottomrule
\end{tabular}
\endgroup\space
\end{table}

Increasing the subset from 1 to 64 draws reduced expected false admissions from 83.10\% to 76.85\% under competing practice and from 71.82\% to 56.07\% under matched practice (Table~\ref{tab:votes}). Both fell, yet the difference widened by 9.50 pp. At a fixed size of eight, requiring unanimity in place of six votes reduced expected false admissions from 78.19\% to 69.10\% under competing practice and from 58.58\% to 45.81\% under matched practice on these lists. This is threshold nesting, which also removes correct votes. Increasing the number of draws can instead produce an admission after abstention, reverse an earlier admission by increasing the required count, or leave it unchanged. For example, suppose independent draws give one wrong name with probability 0.8 each. At a three-quarter threshold, its admission probability is 0.8 for one draw, $0.8^3=0.512$ for three and $0.8192$ for four, when one dissenter is allowed. There is no general monotone decrease in risk with sample size.

\subsection{A concentration calculation under independence}
For comparison, suppose draws are independent and identically distributed conditional on the request, history and procedure. Let $p_i$ be the probability of wrong name $i$, with $\sum_i p_i\le1$. Given $1\le k\le m$ with $2k>m$, the probability of any wrong admission is
\[
 \sum_i B(p_i),\qquad B(p)=\sum_{j=k}^m \binom mj p^j(1-p)^{m-j}.
\]
This follows from disjointness and the binomial marginal for each count. We give a short proof of how moving probability between wrong names affects this expression because curvature alone can give the wrong intuition.

A transfer of mass $u\in[0,y]$ from $y$ to $x$ preserves their sum. Suppose $x\ge y\ge0$ and $x+y\le1$. Differentiating the binomial sum cancels adjacent terms, leaving
\[
 B'(p)=m\binom{m-1}{k-1}
 [p(1-p)]^{m-k} p^{2k-m-1}.
\]
Both exponents are nonnegative. For $a=x+u$ and $b=y-u$, we have $a\ge b$ and $a(1-a)-b(1-b)=(a-b)(1-a-b)\ge0$. Hence $B'(a)\ge B'(b)$ and integrating in $u$ proves the sum cannot decrease. Continuity covers endpoints, including zero probabilities. A zero exponent means a factor of one. Equality is possible, for example when $m=k=1$, or for a bare majority with odd $m$ and all mass on the two names. This is the pairwise transfer argument from majorization theory \citep[Ch.~3]{moa}, applied here on the probability simplex at fixed total wrong probability.

For $m=8,k=6$, the derivative is proportional to $p^5(1-p)^2$, so the second derivative changes sign at $5/7$. Global convexity would be false. Without a strict majority, the disjoint-event sum can double-count ties. With perfectly coupled copies of a single draw, every threshold from one through $m$ returns exactly that draw, and the independent binomial calculation does not apply. Heterogeneous prompts also preclude applying a single tail probability at the pooled mean. These elementary facts motivate keeping the empirical lists intact.
\FloatBarrier
\section{Selection, sharp bounds and ordering}\label{app:rosters}
\subsection{How a quota changes the policy contrast}\label{sec:quota}

We replayed selection on the primary eight attempts. Within each physical copy, we ranked admitted keys by one common retrospective priority and retained at most $\lfloor n_g/4\rfloor$. Competing and matched requests shared slots. Sorting by practice role would mix decisions from different learners. For Equation~\eqref{eq:common}, we counted a false admission only if selected, keeping each original eligible request in the denominator.

\begin{table}[htbp]\centering
\caption{Retrospective selection from the primary votes. Counts pool false selections by procedure (R, A) and role across 323 requests. The last columns give the number of positive interactions and the mean competing-minus-matched change under R less that under A (pp per eligible request, seven worlds, paired 95\% interval).}\label{tab:quota}
\begingroup\small\setlength{\tabcolsep}{4.6pt}\renewcommand{\arraystretch}{1.15}%
\begin{tabular}{@{}lrrrrrr@{}}
\toprule
Capacity & R comp. & R match & A comp. & A match & $>0$ & $I$ [95\%] \\
\midrule
All & 252 & 195 & 41 & 38 & 7 & $17.64\;[11.74, 23.55]$ \\
Half & 146 & 116 & 29 & 27 & 6 & $10.63\;[0.95, 20.31]$ \\
Quarter & 70 & 53 & 13 & 15 & 6 & $6.79\;[-0.72, 14.31]$ \\
Eighth & 34 & 23 & 6 & 6 & 5 & $3.70\;[-0.14, 7.54]$ \\
\bottomrule
\end{tabular}
\endgroup\space
\end{table}

Table~\ref{tab:quota} shows which proposals would survive selection. Without a cap, regeneration would supply 447 wrong lessons among 550 admissions and atomic reconstruction 79 among 426. With the quarter cap, both would fill 156 slots, with 123 wrong lessons for regeneration and 28 for atomic reconstruction. Of 104 shared slots, 85 differ in label. This comparison pools practice roles and asks what kinds of lessons fill the quota.

The practice interaction asks a different question. At quarter capacity, its pooled numerator falls from 54 to $(70-53)-(13-15)=19$ per 323. The equal-world estimate is $+6.79$ pp [$-0.72$, 14.31]. The retrospective paired change from uncapped is $-10.85$ pp $[-17.89,-3.82]$, lower in all seven worlds. Fewer slots mechanically limit the possible effect per request. Absolute burden and the interaction also differ in sensitivity to ordering.

\subsection{An ordering that respects the trained copies}
The replay used a single priority for a key across both copies and both procedures in its world. We encoded the array [world number, subject name, relation name] as compact JSON with no separator spaces and a final line feed. We sorted by increasing hexadecimal SHA-256 digest of the resulting UTF-8 bytes. Relation names for this calculation are \texttt{mentor\_birth\_country} and \texttt{mentor\_work\_city}. The order uses no correctness field. It differs from the original scan order used for first consolidation.

For each physical list, we excluded abstentions. With $C$ correct and $F$ false admissions, we retained $k=\min(C+F,\lfloor n_g/d\rfloor)$, including $d=1$ for all. We recorded role only after choosing the subset. For the interaction, we set the contribution of any nonselected opportunity to zero, whether or not the vote admitted it. Pooling slot totals instead sums over copies before taking the false fraction.

\begin{table}[htbp]\centering
\caption{Practice interactions as defined in Table~\ref{tab:quota}, in pp per eligible request in each world, at four retrospective capacities on the primary sample and at quarter capacity on the repeat sample. The final column separately gives counts of strict events by competing/matched direction from Appendix~\ref{app:diagnostics} on the later sample.}\label{tab:percap}
\begingroup\small\setlength{\tabcolsep}{4.6pt}\renewcommand{\arraystretch}{1.15}%
\begin{tabular}{@{}rrrrrrr@{}}
\toprule
World & All & Half & Quarter & Eighth & Repeat Q & Strict C/M \\
\midrule
64200 & $21.31$ & $6.56$ & $9.84$ & $6.56$ & $9.84$ & 4/1 \\
64201 & $17.95$ & $17.95$ & $10.26$ & $5.13$ & $5.13$ & 3/0 \\
64203 & $8.93$ & $5.36$ & $1.79$ & $0.00$ & $1.79$ & 0/0 \\
64204 & $18.37$ & $-4.08$ & $-4.08$ & $-4.08$ & $-2.04$ & 1/0 \\
64205 & $25.00$ & $25.00$ & $21.43$ & $7.14$ & $17.86$ & 1/0 \\
64208 & $22.86$ & $20.00$ & $2.86$ & $5.71$ & $2.86$ & 0/1 \\
64210 & $9.09$ & $3.64$ & $5.45$ & $5.45$ & $5.45$ & 0/0 \\
\bottomrule
\end{tabular}
\endgroup\space
\end{table}

\subsection{What an order can achieve}
With $0\le k\le C+F$ integer and distinct keys in one list, let $W$ be the number of wrong selections. The inequalities $0\le W\le F$ and $0\le k-W\le C$ give
\begin{equation}
 \max(0,k-C)\le W\le\min(k,F).
\end{equation}
Every integer in this interval is attainable when we can order that list freely. An ordering with exactly $W$ wrong and $k-W$ correct keys in the first $k$ positions suffices. The same proof covers $k=0$, a list with no errors and a quota at least as large as the list. An underfilled nominal quota must use the number actually filled. Allowing repeated keys, variable presentation costs or further group quotas changes the feasible set.

Summing lower and upper bounds gives valid outer limits on total errors over physical lists. They are sharp jointly if list orders can be chosen independently. A common order may forbid simultaneous attainment. For example, two lists can contain the same two keys with opposite correctness patterns. With one slot and a common priority, exactly one of the lists selects a wrong key. The two separate maxima would predict a possible total of two if used as a joint attainable bound. On the primary sample, the two outer intervals are disjoint, so regeneration must yield more errors under any order. The overlap of the bounds on the repeat sample is inconclusive.

\subsection{Changing the common order}
At quarter capacity, the per-copy bounds sum to $[82,156]$ wrong for regeneration and $[0,79]$ for atomic reconstruction. On repeat draws, these ranges overlap, $[83,156]$ and $[0,96]$. The repeat change in interaction from full to quarter is $-10.15$ pp $[-16.82,-3.47]$, lower in six worlds. The bounds alone cannot tell us whether any common order reverses the ranking.

For sensitivity analysis, we assigned each key one uniform random priority per ordering, shared across procedures and copies, with fresh priorities across worlds. We started from digest order within each world in increasing seed order. We used the Python standard pseudorandom generator with seed 506 and 4,096 orderings, taking one random variate per key. On the sorted interaction values, positions 103 and 3,994 (one-based) give the descriptive limits. We kept training assignments and votes fixed.

The quarter interaction averaged 4.69 pp over 4,096 alternative common orders, with 40 nonpositive values. The central 95\% of order values runs from 0.71 to 8.86 pp, with a minimum of $-2.77$. This is variation across rankings of the same observations.

Tables~\ref{tab:quota} and~\ref{tab:percap} distinguish pooled counts from world effects. At half capacity, regeneration and atomic reconstruction each filled 318 slots on the primary draws, with 262 and 56 errors, respectively. At one eighth, they each filled 74, with 57 and 12 errors. We rounded down per copy before summing. On repeat draws at quarter capacity, the counts were 124 and 39, with an interaction of 5.84 pp $[-0.11,11.79]$. On the later lists, exact terminal lookup reduced regeneration errors from 263 to 261 at half capacity and from 125 to 124 at quarter capacity. False admissions give an upper bound on the number of wrong selections from a list, but a quota can keep that number nearly constant as false admissions rise.
\FloatBarrier
\section{Recipient exposures and outcomes}\label{app:history}
\subsection{Design and denominators}
Each Qwen graph (10--19) and OLMo graph (10--12) supplied one factual checkpoint for the first-round branches. Factual rehearsal filled the conclusion slots with facts. Ordinary consolidation took the first 800 completed greedy chains. Substituting true answers for generated ones replaced the object of each ordinary selection with its graph truth. Filtering with backfill skipped wrong answers and taught other keys.

All 10,400 paired selections across 13 model--graph combinations matched in key order. Each stream used 8,000 conclusion presentations (six possible forms per key), 3,920 targeted and 3,920 uniform factual records and 160 general examples. Mean recorded first-consolidation token counts for ordinary and substituted teaching were 297,612 and 297,382 for Qwen, 297,653 and 297,700 for OLMo. These aggregate counts do not guarantee equal supervised token weights or identical gradients.

\begin{table}[htbp]\centering
\caption{Recipient outcomes by graph. Each mislabeled key contributes two forms. Correct answers are out of 3,196 under ordinary teaching/substitution. Copies are repetitions of the original error under ordinary teaching.}\label{tab:seeds}
\begingroup\small\setlength{\tabcolsep}{4.6pt}\renewcommand{\arraystretch}{1.15}%
\begin{tabular}{@{}llrrr@{}}
\toprule
Model & Graph & Forms & Correct & Copies \\
\midrule
Qwen & 10 & 732 & 843/1298 & 678 \\
Qwen & 11 & 642 & 947/1544 & 611 \\
Qwen & 12 & 706 & 884/1451 & 671 \\
Qwen & 13 & 772 & 678/1507 & 611 \\
Qwen & 14 & 604 & 779/1504 & 508 \\
Qwen & 15 & 678 & 881/1469 & 602 \\
Qwen & 16 & 660 & 963/1539 & 624 \\
Qwen & 17 & 662 & 957/1482 & 623 \\
Qwen & 18 & 716 & 780/1467 & 633 \\
Qwen & 19 & 734 & 851/1455 & 698 \\
OLMo & 10 & 322 & 1216/1393 & 285 \\
OLMo & 11 & 362 & 881/1347 & 271 \\
OLMo & 12 & 388 & 993/1297 & 334 \\
\bottomrule
\end{tabular}
\endgroup\space
\end{table}

\subsection{Reproducing the paired scores}
The historical net knowledge score (NK) subtracts from accuracy the fraction of all direct opportunities reproducing a false label in that learner's own record. With truth substitution, the penalty vanishes mechanically, so
\begin{equation}
 \Delta\mathrm{NK}=\Delta\mathrm{accuracy}+\mathrm{penalty}_{\rm ordinary}.
 \label{eq:nk}
\end{equation}
About half of each net gain in Table~\ref{tab:recipients} comes from the second term.

For Qwen, Table~\ref{tab:seeds} gives $8{,}563-6{,}259$ over $31{,}960$ forms under ordinary teaching. Substitution gives $14{,}716$ with no penalty. The unrounded difference is $12{,}412/31{,}960$. Accuracy contributes $6{,}153/31{,}960$ of that increase. The other term is the ordinary penalty, irrespective of how many errors remained in the new predictions. For OLMo, the analogous numerators are $3{,}090-890$ and $4{,}037$ over $9{,}588$. This gives 32.23\% and 42.10\% accuracy before deducting the ordinary penalty.

For the narrower support, we identified each wrong key and its generated name in the ordinary list. On both evaluation forms and in every arm, we counted an error copy only when the prediction matched that particular name. On the 6,906 affected Qwen forms, error copies fell from 6,259 to 21, and correct answers rose from 5 to 6,123 after substituting truths for the ordinary labels. On the 1,072 OLMo forms, copies fell from 890 to 8 and correct answers rose from 0 to 840. This avoids an arm-dependent definition. On Qwen, the rehearsal-only and backfill arms copied 150 and 244 of these errors, respectively. Their correct counts on these same 6,906 forms were 14 and 151. Backfill can supply correct answers on other keys while giving little help on these.

For the downstream comparison, we identified round-one three-step questions whose two-step prefix was recorded falsely by the ordinary arm. We scored the same questions in both arms via the composite premise and via its elementary components. For the graph counts in Table~\ref{tab:depr}, each greedy ending contributed once per procedure. Incorrect and unresolved endings both scored zero. The analysis data preserve correctness indicators for this comparison, without the response text. We averaged graph accuracies equally.

For phase two, we excluded all earlier subject--relation facts regardless of template, using both earlier recall panels. We confirmed identical gold values and positive exposure, then compared new names with prior graph subjects, objects and derived evaluation keys. All 3,600 forms per graph remained. Training targeted 20\% replay, with two completed epochs per learner. Substitution minus ordinary teaching yielded $-52$ correct forms in Qwen and $-15$ in OLMo (Section~\ref{sec:recipient}). On the older panel of 4,002 forms per graph, the corresponding differences were $+0.31$ $[-0.28,0.90]$ and $-1.85$ $[-3.98,0.29]$ pp. New graph facts need not be equally difficult for the two starting models.

\begin{table}[htbp]\centering
\caption{Ordinary/substituted counts by graph. R and A count correct endings on Dep. questions. $I$ gives the change in R minus the change in A (substitution minus ordinary teaching). Retained gives later correct direct answers on the original error forms in Table~\ref{tab:seeds}. New facts counts correct answers out of 3,600. The interaction is in pp.}\label{tab:depr}
\begingroup\small\setlength{\tabcolsep}{4.6pt}\renewcommand{\arraystretch}{1.15}%
\begin{tabular}{@{}lrrrrrrr@{}}
\toprule
Model & Graph & Dep. & R & A & $I$ (pp) & Retained & New facts \\
\midrule
Qwen & 10 & 317 & 11/255 & 135/134 & 77.29 & 1/254 & 3177/3152 \\
Qwen & 11 & 274 & 10/248 & 131/124 & 89.42 & 0/174 & 3203/3130 \\
Qwen & 12 & 290 & 8/196 & 135/139 & 63.45 & 4/123 & 3176/3159 \\
Qwen & 13 & 326 & 10/278 & 171/166 & 83.74 & 0/288 & 3108/3088 \\
Qwen & 14 & 239 & 9/171 & 83/91 & 64.44 & 5/123 & 3203/3175 \\
Qwen & 15 & 281 & 4/230 & 133/131 & 81.14 & 1/221 & 3210/3239 \\
Qwen & 16 & 274 & 8/226 & 121/115 & 81.75 & 6/145 & 3127/3171 \\
Qwen & 17 & 276 & 10/235 & 128/142 & 76.45 & 2/106 & 3237/3180 \\
Qwen & 18 & 288 & 13/186 & 124/125 & 59.72 & 3/255 & 3210/3253 \\
Qwen & 19 & 293 & 9/148 & 146/127 & 53.92 & 2/178 & 3118/3170 \\
\addlinespace
OLMo & 10 & 137 & 6/72 & 65/59 & 52.55 & 0/144 & 3315/3303 \\
OLMo & 11 & 152 & 6/68 & 72/61 & 48.03 & 1/169 & 3210/3222 \\
OLMo & 12 & 159 & 6/120 & 74/73 & 72.33 & 1/232 & 3275/3260 \\
\bottomrule
\end{tabular}
\endgroup\space
\end{table}

\subsection{Selecting a policy after three rounds}

At round three, the pool contained 3,000 keys and 6,000 direct forms. Only pool forms counted. The penalty used the latest false answer in the respective learner's record. For each Qwen graph, the 12 November internal plan (Appendix~\ref{sec:scope}) specified taking the highest net score among greedy selection, agreement and premise rechecking. The margin over factual rehearsal reached at least 10 pp in all 10 graphs, with 8 required. The mean advantage was $+23.60$ $[22.48,24.72]$ pp. The OLMo comparison was descriptive, $+31.41$ $[30.41,32.40]$. Choosing the best policy after observing its outcome supplies no rule for choosing one in advance. For fixed greedy consolidation alone, the corresponding advantages were $+8.32$ $[7.16,9.49]$ and $+19.83$ $[18.11,21.55]$. Evidence for the proposed decline in two-step precision was mixed, with $+1.9$ points of decline $[-0.8,4.6]$ in Qwen.
\space
\section{Checking a lesson and correcting a learner}\label{app:checking}
\subsection{Checks across training histories}
Three policies shared an initial consolidation on the learner's own six-of-eight selections. In rounds two and three, \emph{self} used the learner's eight atomic chains, the \emph{factual proposer} supplied votes from a separately maintained factual rehearsal model, and \emph{agreement} required the two votes to admit the same answer, each by at least six of eight. Recipients studied conclusions in all three policies. By the last round, their histories had diverged.

The checking studies used Qwen seeds 20--29 and OLMo seeds 40--49. Each graph contributed a single pairwise comparison after pooling the relevant rounds within that graph. In rounds two and three, we scanned 2,000 two-step and 1,000 three-step questions in blocks of 500 until we reached the quota or exhausted the pool. Common scans counted the entire overlap, including the rest of the block in which we reached 800 admissions. Each policy selected 1,600 keys over the two rounds per graph. Final net knowledge used 6,000 direct answers per graph.

The internal plans of 20 and 22 November (Appendix~\ref{sec:scope}) specified two comparisons of agreement with self. First, the ratio of false admissions on common scans had to be at most one half in at least nine of ten graphs. Both families achieved ten. The mean of within-graph reductions was 91.19\% for Qwen and 87.66\% for OLMo. The corresponding pooled reductions were 91.28\% and 87.70\%. Second, let $N_j$ denote final net knowledge with policy $j$. For a reference gap of at least 0.05, the recovery fraction is
\[
 \frac{N_{\rm agreement}-N_{\rm self}}
 {N_{\rm truth\ filter}-N_{\rm self}}.
\]
At least half the gap had to be recovered on nine graphs. Both families reached nine, with mean recovery 79.36\% and 65.33\%. The rule was informed by prior pilots. The reference filters and refills its list, so it is neither the substitution comparator nor a theoretical optimum. These rules did not require superiority over the factual proposer at equal cost.

In the joint policy, we used related seeds for the two sampled streams. Common initialization, factual training and prompts give other reasons to expect correlated errors. Conditional independence is unnecessary for the observed joint admissions. It would be inappropriate to predict them by multiplying two marginal probabilities. Without a matched ensemble of equally trained models, the comparison cannot isolate the effect of diversity.

\subsection{The cost of checking a proposed lesson}\label{sec:prevention}
\begin{table}[htbp]\centering
\caption{Common scans in rounds two and three, ten graphs per family. $N$ counts shared queries including the last block. $C$ and $F$ count correct and false admissions. Subscript 0 denotes the rival policy, 1 joint agreement. $\Delta U_2$ is agreement minus rival in correct admissions less twice false admissions.}\label{tab:common}
\begingroup\small\setlength{\tabcolsep}{4.6pt}\renewcommand{\arraystretch}{1.15}%
\begin{tabular}{@{}llrrrrrr@{}}
\toprule
Model & Rival & $N$ & $C_0$ & $F_0$ & $C_1$ & $F_1$ & $\Delta U_2$ \\
\midrule
Qwen & Self & 30500 & 15464 & 3224 & 12408 & 281 & $2830$ \\
Qwen & Factual proposer & 30000 & 17613 & 2538 & 12240 & 278 & $-853$ \\
OLMo & Self & 30000 & 19273 & 2682 & 16838 & 330 & $2269$ \\
OLMo & Factual proposer & 29500 & 21015 & 1844 & 16527 & 325 & $-1450$ \\
\bottomrule
\end{tabular}
\endgroup\space
\end{table}

\topic{On the same queries.}
Agreement avoids many self-generated errors but also forfeits correct answers. Against the factual proposer alone, it loses 5,373 correct Qwen admissions to avoid 2,260 wrong ones. At two units per error, agreement loses 853 utility units in Qwen and 1,450 in OLMo (Table~\ref{tab:common}). The two rivals have different common scan lengths. The price of an error is illustrative. Raising it to five reverses this utility comparison.

\begin{table}[htbp]\centering
\caption{Actual training with 16,000 retained labels per policy and family over the last two rounds. Scans count queries, chains count requested trajectories and Rate is the percentage of false selections. Final NK is graph-mean net knowledge after round three.}\label{tab:cost}
\begingroup\small\setlength{\tabcolsep}{4.6pt}\renewcommand{\arraystretch}{1.15}%
\begin{tabular}{@{}llrrrrr@{}}
\toprule
Model & Source & Scans & Chains & False & Rate (\%) & Final NK \\
\midrule
Qwen & Self & 30500 & 244000 & 2741 & 17.13 & 0.26968 \\
Qwen & Factual proposer & 30000 & 240000 & 2017 & 12.61 & 0.30705 \\
Qwen & Agreement & 44500 & 712000 & 369 & 2.31 & 0.36468 \\
OLMo & Self & 30000 & 240000 & 1949 & 12.18 & 0.33532 \\
OLMo & Factual proposer & 29500 & 236000 & 1285 & 8.03 & 0.35933 \\
OLMo & Agreement & 31000 & 496000 & 313 & 1.96 & 0.39385 \\
\bottomrule
\end{tabular}
\endgroup\space
\end{table}

\topic{With 800 selections per round.}
Agreement yields fewer wrong lessons and higher final net knowledge than the factual proposer. The net knowledge advantages were $+5.76$ pp [4.11, 7.41] in Qwen and $+3.45$ pp [2.33, 4.57] in OLMo. This comparison of trained policies includes the extra search, changed recipients and the penalty in Equation~\eqref{eq:nk}. The comparison with the factual proposer was secondary.

\topic{At an equal chain budget.}
Agreement required 2.97 times as many trajectories as the factual proposer in Qwen and 2.10 times as many in OLMo (Table~\ref{tab:cost}). Given eight chains per factual query, the sixteen-chain joint policy can inspect at most half as many queries. Even crediting it with the most favorable placement of its correct admissions and no errors leaves a shortfall of at least 297 and 2,577 utility units, respectively, on the observed common scans. This bound compares proposals. No recipient was trained under that reallocation. Requested chains also omit differences in stopping, token count and the cost of maintaining the checker.

Writing $C_0,F_0$ for the factual proposer's common-scan counts and $C_1,F_1$ for agreement, the change in utility at error price $\lambda$ equals $\lambda(F_0-F_1)-(C_0-C_1)$. The crossover prices are $5{,}373/2{,}260$ for Qwen and $4{,}488/1{,}519$ for OLMo. The stricter chain comparison assumes the same ordered common stream, no new draws and eight requested trajectories for each contributing learner. If the factual proposer examines $n$ queries, the joint policy can examine at most $\lfloor n/2\rfloor$. Its utility at nonnegative error price is at most $\min(C_1,\lfloor n/2\rfloor)$ even if every correct admission could be placed first. Per-graph or per-round floors can only tighten the pooled ceiling. Searching outside this common support, generating replacement labels or using adaptive early exits changes the problem.

\subsection{Stabilization and bypass}
The 4B stabilization contrast reused worlds 64201, 64204, 64205, 64208 and 64210. Each of two practice copies per world received matched supervised updates with weights of 0 or 2 on a Kullback--Leibler (KL) penalty for divergence from earlier outputs. Both used joint gradient clipping at 1, 352 steps, effective batch 32, microbatch 8 and learning rate $3\times10^{-5}$. The observed comparison averages copies within world. One interrupted condition was replaced before outcome inspection. All five worlds were retained, including 64204, whose first copy missed a focal acquisition threshold (90.74\% versus 96.30\% without stabilization). In total, 9 of 10 copies passed the acquisition checks.

\begin{table}[htbp]\centering
\caption{Stabilization minus no penalty, then atomic reconstruction minus R with stabilization. Paired changes with 95\% intervals in pp averaged over copies within history, then over five histories. Clean outcomes score 206 competing requests across copies at 48 of 64. Old errors score individual draws on 460 unassigned error opportunities, 64 draws each.}\label{tab:preserve}
\begingroup\small\setlength{\tabcolsep}{4.6pt}\renewcommand{\arraystretch}{1.15}%
\begin{tabular}{@{}llr@{}}
\toprule
Comparison & Event & Change [95\% interval]\\
\midrule
Stabilization, clean & Correct admission & $+53.00\,[31.72, 74.27]$\\
 & False admission & $-75.06\,[-81.54,-68.58]$\\
\addlinespace
Stabilization, old errors & Same wrong intermediate & $+59.35\,[43.19, 75.50]$\\
\addlinespace
Atomic vs.\ R, stabilized & Same wrong intermediate & $-70.12\,[-82.24, -58.01]$\\
 & Correct intermediate & $+45.62\,[35.96, 55.27]$\\
\bottomrule
\end{tabular}
\endgroup\space
\end{table}

\topic{Keeping truths and errors.}
Stabilization improved clean final decisions (Table~\ref{tab:preserve}). On the separate error panel, the frequency of regenerating the exact old mistake rose from 17.60\% to 76.95\%. With stabilization, the overall false admission rate changed from 73.71\% to 71.85\%, a difference of $-1.86$ pp $[-13.76,10.05]$. A different mistake can replace the original one when the model is free to change.

\topic{Bypass versus revision.}
Asking the elementary questions on the stabilized weights reduced reproduction of that particular wrong intermediate and recovered many correct ones. Switching procedures delivers no corrective instruction. Direct correction was tested separately in two different development histories. Each of 12 candidate policies contributed 4 evaluations. All 48 showed uptake, 33 showed propagation under the study's criterion and 28 also met its safeguards. Of these 28, only 2 had positive final regeneration utility, counting one unit per correct admission and subtracting two per error. No candidate met the joint requirements in all 4 evaluations. These repeated development measurements support neither reliable downstream repair nor a claim that correction never propagates.

\subsection{An absolute recall threshold stopped the 4B comparison}
A separate one-history 4B pilot yielded 204, 144 and 35 wrong selections per 1,600 for self, the factual proposer and agreement, respectively. One history cannot establish how the effect varies across worlds.

A separate 4B validation planned five reused worlds with paired copies. The factual alternative needed at least 3,240 correct direct answers out of 3,600 and a deficit no greater than 108 relative to the generator. The first world passed on both copies with 3,312 and 3,265 correct. The second reached 3,205 and 3,220 against 3,276 and 3,268 for the generator. Both relative differences were acceptable, but both absolute scores failed. The remaining three worlds were unattempted. Partial records covered 78 of 412 and 80 of 400 planned cells in the two sets. None was scored for efficacy. A failure at this floor cannot establish equivalence or ineffectiveness of joint checking at 4B.

\subsection{Can a recipient retain old answers while studying correct ones?}
A different 4B qualification used worlds 64200 and 64203. Four variants changed the rehearsal pool or the prompts and weight used for output stabilization. Within a world, each studied the same correct answers. Gains on paraphrases of taught questions ranged from 78.47 to 82.64 points across the eight evaluations. Six missed a separate 85\% exact fit criterion. Two also missed a three-point tolerance on general person facts despite acceptable aggregate scores on a narrower set of frequent facts and geography.

The binding constraint was the loss of previously correct regeneration votes on 64 draws. The four recipes lost 25, 25, 24 and 21 of 58 in the first world and 14, 15, 11 and 12 of 52 in the second, against a limit of 5. These counts order the recipes by original rehearsal, rehearsal on clean earlier paths and the latter with extra prompts for taught subjects at KL weights two and four. Across all recipes, 128 of 147 losses were abstentions. These are repeated measurements on two development histories. The screen stopped the comparison of transferred proposals. It provides no ranking of teachers.
\FloatBarrier
\section{Common-lesson measurements by graph}\label{app:lessons}

For each copy, we used the optimizer and precision settings in Appendix~\ref{app:settings}, with a fresh optimizer and a constant learning rate of $3\times10^{-5}$ from the first update. The 12 training templates for each of the 200 assignments yielded 2,400 records. We trained on 100 batches of 32 records, a full shuffled pass and 800 records from the next pass. After each ten updates, we asked for each answer greedily using the first held-out wording. We discarded each copy at step 100. A failure to reach criterion would be right-censored there. All copies reached it.

Table~\ref{tab:steps} shows every first crossing for the two competing uses of a fixed training budget. Table~\ref{tab:losses} gives the corresponding mean training loss and terminal recall. Only the 13 pretrained references have all ten recall measurements. For the 264 probes after rounds 1--3, the records give first crossing, final recall and mean loss. Each graph reused one lesson with names reserved outside ordinary world and demonstration data. The answers are drawn from familiar values and could sometimes be guessed. The protocol cannot rule out every earlier string occurrence in pretraining.

\begin{table}[htbp]\centering
\caption{First step with at least 180 of 200 correct at ten-step checks. Base is a separate run of the same lesson from the pretrained model. Start is the first factual checkpoint before consolidation, unavailable for OLMo. Paired entries give factual rehearsal/consolidation. Truth 1 substitutes correct labels at the first round.}\label{tab:steps}
\begingroup\small\setlength{\tabcolsep}{4.6pt}\renewcommand{\arraystretch}{1.15}%
\begin{tabular}{@{}lrrrrrrr@{}}
\toprule
Model & Graph & Base & Start & Round 1 & Round 2 & Round 3 & Truth 1 \\
\midrule
Qwen & 10 & 70 & 40 & 40/40 & 30/40 & 30/30 & 30 \\
Qwen & 11 & 70 & 30 & 30/30 & 30/30 & 30/30 & 30 \\
Qwen & 12 & 60 & 40 & 40/40 & 30/30 & 30/30 & 30 \\
Qwen & 13 & 70 & 40 & 40/40 & 30/40 & 30/40 & 40 \\
Qwen & 14 & 60 & 40 & 40/40 & 30/30 & 30/30 & 40 \\
Qwen & 15 & 70 & 40 & 30/30 & 30/30 & 30/30 & 40 \\
Qwen & 16 & 70 & 40 & 40/40 & 30/40 & 30/30 & 40 \\
Qwen & 17 & 70 & 40 & 40/40 & 30/40 & 30/30 & 40 \\
Qwen & 18 & 60 & 40 & 40/40 & 30/30 & 30/30 & 40 \\
Qwen & 19 & 70 & 40 & 40/40 & 30/30 & 30/30 & 40 \\
\addlinespace
OLMo & 10 & 50 & --- & 30/30 & 30/30 & 30/30 & 30 \\
OLMo & 11 & 50 & --- & 30/30 & 30/30 & 30/30 & 30 \\
OLMo & 12 & 50 & --- & 30/30 & 30/30 & 30/30 & 30 \\
\bottomrule
\end{tabular}
\endgroup\space
\end{table}

\begin{table}[htbp]\centering
\caption{Mean loss on the training stream and percent correct at step 100 on the held-out wording. Reh. denotes factual rehearsal and Cons. consolidation. Truth denotes substitution. Loss averages the 100 update values, then the histories.}\label{tab:losses}
\begingroup\small\setlength{\tabcolsep}{4.6pt}\renewcommand{\arraystretch}{1.15}%
\begin{tabular}{@{}lrrrrrr@{}}
\toprule
Model & Round & Reh. loss & Cons. loss & Truth loss & Reh. (\%) & Cons. (\%) \\
\midrule
Qwen & 1 & 0.96525 & 0.97292 & 0.96914 & 99.90 & 100.00 \\
Qwen & 2 & 0.94657 & 0.95498 & 0.95139 & 99.85 & 100.00 \\
Qwen & 3 & 0.93157 & 0.94239 & 0.93922 & 100.00 & 100.00 \\
\addlinespace
OLMo & 1 & 0.83798 & 0.83660 & 0.83726 & 100.00 & 100.00 \\
OLMo & 2 & 0.84238 & 0.84264 & 0.84097 & 100.00 & 100.00 \\
OLMo & 3 & 0.83541 & 0.84130 & 0.83608 & 100.00 & 100.00 \\
\bottomrule
\end{tabular}
\endgroup\space
\end{table}

At round one, mean loss under consolidation minus rehearsal was $+0.00768$ in Qwen and $-0.00138$ in OLMo. Both intervals include zero (Table~\ref{tab:stepdata}). Qwen consolidation also had higher loss than the factual start by $0.04810$ $[0.03603,0.06017]$. In a separate retrospective comparison, truth substitution versus ordinary consolidation gave 2 earlier crossings, 7 ties and 1 later crossing in Qwen, a mean difference of $-1.00$ updates $[-5.06,3.06]$. All 3 OLMo pairs tied.

With first-round rehearsal, the two Qwen histories below perfect final recall each missed one question. The consolidation advantage in terminal accuracy was $+0.10$ pp $[-0.05,0.25]$. Both OLMo policies reached perfect final recall. A tie leaves the time of the first actual crossing unresolved. Recall could cross and fall between checks, even before the last observed subthreshold score. Mean training loss is sensitive to early steps and to the likelihood of training tokens, without identifying held-out recall at those steps.

In the separate checking series, copies after round three reached criterion at 33 versus 31 steps on average for agreement versus the factual proposer in Qwen, $+2$ $[-2.52,6.52]$. OLMo tied at 30 throughout this comparison. The corresponding mean loss differences were $+0.00148$ $[-0.00326,0.00621]$ and $+0.00100$ $[-0.00134,0.00334]$. These comparisons reuse ten graphs per family from the policy test. They concern recipients with different histories and search costs.
\FloatBarrier
\section{What could be tested on authentic data?}\label{app:transport}
\subsection{Factual relations and the direction of an error}
In a doctoral-advisor design based on Wikidata, each of two development sets began with 160 requests. Removing four employment pairs per set for overlapping or nested locations left 152 per set for screening. This is a check on whether proposed contrasts have unambiguous endpoints. A database statement can omit another employer, time period or legitimate place description. The proposed occupation practice control also changes the assignment from the two-relation synthetic experiment. No paired model outcome follows from these screened counts.

A Nobel biographical screen did not supply a qualifying pair free of answer cues. Financial and reading-comprehension screens also encountered insufficient controls. Plans to change the comparator cannot supply a missing outcome.

A separate controlled biographical pilot did train and evaluate a model. After training, two strata of 64 items each had eight direct draws per item. On questions asking for the subject's own city, the stratum without composed supervision answered correctly on 69.92\% of draws and the taught stratum on 15.23\%. A reverse-role city was produced on 15.04\% and 70.31\%, respectively. It was modal for 10 and 47 items. This direction of intrusion differs from answering about the subject when asked about a related person.

The strata are different items measured after training. The worked teaching dose and direct own-fact exposure also differ in frequency. There is no item-level before--after comparison in these percentages. They cannot establish that teaching overwrote an answer the same model had previously supplied on that item. The progression criterion used pairs rather than individual items. Of 32 pairs in each stratum, 0 and 7 qualified against a requirement of at least 16 in one stratum. The paired continuation was therefore unavailable.

\subsection{Table and multi-document questions}
TAT-QA requires combining tabular and textual financial information \citep{tat}. In a feasibility exercise with 11 targets in each of two histories, the first stage required at least 6 eligible cases overall and at least 4 in one history. There were none among 22. Among 528 intermediate attempts, there were 0 correct and 466 copies of an input. Subsequent diagnostics ran the base model and two earlier trained states. Of 20,520 planned response positions, 18,748 had responses. The remaining 1,772 downstream positions were charged as failures.

A supplied-operation diagnostic separated arithmetic with given inputs from retrieval of those inputs. The base model succeeded on 28 and 29 of 33 simpler operations in two readings but only 4 and 3 of 11 terminal questions. A separate exact arithmetic replay on retrieved operands found support for all required input pairs and the atomic path on 1 of 11 cases in one history and 3 in the other, with 1 shared case. The new stored-answer probe gave zero correct votes at threshold on 33 requests per history. These outcomes do not distinguish failure to acquire a summary from failure to retain or elicit it. They also leave no qualifying intervention estimate.

HotpotQA questions can require evidence from several documents \citep{hot}. A structural scan of 90,447 training questions narrowed to 26 mechanical candidates, 24 single-path cases and 3 fixed film blocks. Even 3 blocks fell below the required 4. None cleared the proposed controls. Alternative donor choices can reuse the same target. They cannot be counted as independent histories. A subsequent genre comparison concerned different films and a different estimand. These were screens for possible studies, without a qualified paired practice outcome.

The distinction across these examples is practical. More precise scoring can clarify where an executed task failed. It cannot supply an unobserved paired outcome. A future study would need to separate previously screened material from new evaluation cases, count independent connected components, freeze the exposure comparison, verify competence on both procedures and report every attempted history before making a claim about transfer.
\FloatBarrier
\section{Study designs and dated protocols}\label{sec:scope}

The study team's dated internal protocols distinguish planned endpoints from analyses of completed results. We rely on these internal records and make no claim of public preregistration. All dates in this appendix are in 2026.

\topic{Small-model protocols.}
The 12 November decision plan specified the best of three consolidation policies against factual rehearsal in Qwen at round three. The OLMo comparison was descriptive. The plans of 20 November for the second study and 22 November for transfer to OLMo specified agreement versus self for common-scan errors and recovery of the gap to truth filtering. The comparisons against a factual proposer are secondary. We treat the restricted access analysis, the paired intersections, the dependent-question comparisons and the common-lesson policy contrasts as retrospective.

\topic{Practice assignments.}
The 29 November independent Qwen competing-exposure plan specified the regeneration comparison in the smaller model. Its exploratory procedure difference informed the 4 December \emph{Prospective Qwen3-4B route-by-exposure confirmation}, which specified the 4B false admission interaction and decision rule (Appendix~\ref{app:paired}). The 5 December measurement extension and 6 December recovery amendment changed the additional measurements and the completion rule, respectively (Appendix~\ref{app:protocol}). The 10 December sampling plan concerned fresh trajectories on fixed weights. We report the expanded seven-world analysis as secondary and the quota and ordering calculations as retrospective.

\topic{Worked and separate instruction.}
The 7 December acquisition plan concerned intermediate answers on the original wording. The 8 December common-start rehearsal plan specified correct regeneration admissions as primary and anticipated a directional comparison across procedures. We reconstructed the paired difference from the completed observations and report its estimate and interval retrospectively.

Generative AI assisted with study planning, experimental execution, analysis and evidence reconciliation. Fixed rules scored synthetic answers against world facts. AI also assisted with a blinded semantic assessment in a separate exploratory study that supplied none of the paired estimates here. AI-assisted checks do not constitute independent human review.

Tables~\ref{tab:map} and~\ref{tab:synthesis} map the experiments to the questions in Section~\ref{sec:opening}.

\begin{table}[htbp]\centering
\caption{Each comparison pairs learners within a factual history. Rows one and four share graphs. The two 4B series share five worlds. We do not pool across rows.}\label{tab:map}
\small\renewcommand{\arraystretch}{1.16}
\begin{tabular}{@{}>{\raggedright\arraybackslash}p{.225\linewidth}>{\raggedright\arraybackslash}p{.325\linewidth}>{\raggedright\arraybackslash}p{.37\linewidth}@{}}
\toprule
Histories & Training comparison & Test on the resulting models\\\midrule
Qwen 0.6B (10), OLMo 1B (3) & Study selected conclusions or rehearse facts & Direct and chained answers on derivable keys, then a common lesson\\
Qwen 4B (8) & Group or separate clauses, then vary rehearsal after worked teaching & Held-out combinations, wording and downstream use\\
Qwen 4B (7 of 12) & Repeat a competing truth or a matched truth & Wrong answers proposed for further teaching, then quota replay\\
Same smaller models & Study true or generated labels on the same keys & Errors copied, dependent answers and later factual recall\\
\bottomrule
\end{tabular}
\end{table}

\begin{table}[htbp]\centering
\caption{How the eight component questions relate to the three research questions.}\label{tab:synthesis}
\small\renewcommand{\arraystretch}{1.2}
\begin{tabular}{@{}ll>{\raggedright\arraybackslash}p{.30\linewidth}>{\raggedright\arraybackslash}p{.405\linewidth}@{}}
\toprule
Item & RQ & Measured quantity & Limit of the comparison\\\midrule
Q0 & 1 & Truth beyond greedy access & A different prompt or sample can still work.\\
Q1 & 1, 2 & Direct and dependent use & A paraphrase can defeat transfer.\\
Q2 & 2 & Practice interaction & Assignments couple subjects.\\
Q3 & 2 & Error and candidate counts & A finite sample cannot rule out recall.\\
Q4 & 2 & Lookup and selection & Better endings may yield worse votes.\\
Q5 & 2, 3 & Protection and checking & Errors can persist. Cost affects rankings.\\
Q6 & 1--3 & Authentic-data screens & No paired practice effect was estimated.\\
Q7 & 3 & Recipients and later lessons & Ties leave finer timing and drift unresolved.\\
\bottomrule
\end{tabular}
\end{table}
\FloatBarrier

\begin{thebibliography}{24}
\providecommand{\natexlab}[1]{#1}
\providecommand{\url}[1]{\texttt{#1}}
\expandafter\ifx\csname urlstyle\endcsname\relax
  \providecommand{\doi}[1]{doi: #1}\else
  \providecommand{\doi}{doi: \begingroup \urlstyle{rm}\Url}\fi

\bibitem[Berglund et~al.(2023)Berglund, Tong, Kaufmann, Balesni, Stickland,
  Korbak, and Evans]{rev}
Lukas Berglund, Meg Tong, Max Kaufmann, Mikita Balesni, Asa~Cooper Stickland,
  Tomasz Korbak, and Owain Evans.
\newblock {The Reversal Curse: LLMs trained on ``A is B'' fail to learn ``B is
  A''}.
\newblock arXiv:2309.12288v4, 2023.
\newblock URL \url{https://arxiv.org/abs/2309.12288v4}.

\bibitem[Chen et~al.(2021)Chen, Tworek, Jun, Yuan, de~Oliveira~Pinto, Kaplan,
  Edwards, Burda, Joseph, Brockman, Ray, Puri, Krueger, Petrov, Khlaaf, Sastry,
  Mishkin, Chan, Gray, Ryder, Pavlov, Power, Kaiser, Bavarian, Winter, Tillet,
  Such, Cummings, Plappert, Chantzis, Barnes, Herbert-Voss, Guss, Nichol,
  Paino, Tezak, Tang, Babuschkin, Balaji, Jain, Saunders, Hesse, Carr, Leike,
  Achiam, Misra, Morikawa, Radford, Knight, Brundage, Murati, Mayer, Welinder,
  McGrew, Amodei, McCandlish, Sutskever, and Zaremba]{chen}
Mark Chen, Jerry Tworek, Heewoo Jun, Qiming Yuan, Henrique~Ponde
  de~Oliveira~Pinto, Jared Kaplan, Harri Edwards, Yuri Burda, Nicholas Joseph,
  Greg Brockman, Alex Ray, Raul Puri, Gretchen Krueger, Michael Petrov, Heidy
  Khlaaf, Girish Sastry, Pamela Mishkin, Brooke Chan, Scott Gray, Nick Ryder,
  Mikhail Pavlov, Alethea Power, Lukasz Kaiser, Mohammad Bavarian, Clemens
  Winter, Philippe Tillet, Felipe~Petroski Such, Dave Cummings, Matthias
  Plappert, Fotios Chantzis, Elizabeth Barnes, Ariel Herbert-Voss,
  William~Hebgen Guss, Alex Nichol, Alex Paino, Nikolas Tezak, Jie Tang, Igor
  Babuschkin, Suchir Balaji, Shantanu Jain, William Saunders, Christopher
  Hesse, Andrew~N. Carr, Jan Leike, Josh Achiam, Vedant Misra, Evan Morikawa,
  Alec Radford, Matthew Knight, Miles Brundage, Mira Murati, Katie Mayer, Peter
  Welinder, Bob McGrew, Dario Amodei, Sam McCandlish, Ilya Sutskever, and
  Wojciech Zaremba.
\newblock {Evaluating Large Language Models Trained on Code}.
\newblock arXiv:2107.03374v2, 2021.
\newblock URL \url{https://arxiv.org/abs/2107.03374v2}.

\bibitem[Chen et~al.(2024)Chen, Deng, Yuan, Ji, and Gu]{spin}
Zixiang Chen, Yihe Deng, Huizhuo Yuan, Kaixuan Ji, and Quanquan Gu.
\newblock {Self-Play Fine-Tuning Converts Weak Language Models to Strong
  Language Models}.
\newblock arXiv:2401.01335v3, 2024.
\newblock URL \url{https://arxiv.org/abs/2401.01335v3}.

\bibitem[Finn et~al.(2017)Finn, Abbeel, and Levine]{finn}
Chelsea Finn, Pieter Abbeel, and Sergey Levine.
\newblock {Model-Agnostic Meta-Learning for Fast Adaptation of Deep Networks}.
\newblock In \emph{Proceedings of the 34th International Conference on Machine
  Learning}, volume~70 of \emph{Proceedings of Machine Learning Research},
  pages 1126--1135. PMLR, 2017.
\newblock URL \url{https://proceedings.mlr.press/v70/finn17a.html}.

\bibitem[Hsieh et~al.(2023)Hsieh, Li, Yeh, Nakhost, Fujii, Ratner, Krishna,
  Lee, and Pfister]{hsieh}
Cheng-Yu Hsieh, Chun-Liang Li, {Chih-Kuan} Yeh, Hootan Nakhost, Yasuhisa Fujii,
  Alexander Ratner, Ranjay Krishna, Chen-Yu Lee, and Tomas Pfister.
\newblock {Distilling Step-by-Step! Outperforming Larger Language Models with
  Less Training Data and Smaller Model Sizes}.
\newblock In \emph{{Findings of the Association for Computational Linguistics:
  ACL 2023}}, pages 8003--8017. Association for Computational Linguistics,
  2023.
\newblock \doi{10.18653/v1/2023.findings-acl.507}.
\newblock URL \url{https://aclanthology.org/2023.findings-acl.507/}.

\bibitem[Huang et~al.(2024)Huang, Block, Foster, Rohatgi, Zhang, Simchowitz,
  Ash, and Krishnamurthy]{huang}
Audrey Huang, Adam Block, Dylan~J. Foster, Dhruv Rohatgi, Cyril Zhang, Max
  Simchowitz, Jordan~T. Ash, and Akshay Krishnamurthy.
\newblock {Self-Improvement in Language Models: The Sharpening Mechanism}.
\newblock arXiv:2412.01951v2, 2024.
\newblock URL \url{https://arxiv.org/abs/2412.01951v2}.

\bibitem[Jiang et~al.(2019)Jiang, Xu, Araki, and Neubig]{jiang}
Zhengbao Jiang, Frank~F. Xu, Jun Araki, and Graham Neubig.
\newblock {How Can We Know What Language Models Know?}
\newblock arXiv:1911.12543v2, 2019.
\newblock URL \url{https://arxiv.org/abs/1911.12543v2}.

\bibitem[Ju et~al.(2024)Ju, Chen, Yuan, Zhang, Du, Zheng, and Liu]{ju}
Tianjie Ju, Yijin Chen, Xinwei Yuan, Zhuosheng Zhang, Wei Du, Yubin Zheng, and
  Gongshen Liu.
\newblock {Investigating Multi-Hop Factual Shortcuts in Knowledge Editing of
  Large Language Models}.
\newblock In \emph{Proceedings of the 62nd Annual Meeting of the Association
  for Computational Linguistics (Volume 1: Long Papers)}, pages 8987--9001.
  Association for Computational Linguistics, 2024.
\newblock \doi{10.18653/v1/2024.acl-long.486}.
\newblock URL \url{https://aclanthology.org/2024.acl-long.486/}.

\bibitem[Lake and Baroni(2018)]{lake}
Brenden Lake and Marco Baroni.
\newblock {Generalization without Systematicity: On the Compositional Skills of
  Sequence-to-Sequence Recurrent Networks}.
\newblock In \emph{{Proceedings of the 35th International Conference on Machine
  Learning}}, volume~80 of \emph{Proceedings of Machine Learning Research},
  pages 2873--2882. PMLR, 2018.
\newblock URL \url{https://proceedings.mlr.press/v80/lake18a.html}.

\bibitem[Lopez-Paz and Ranzato(2017)]{gem}
David Lopez-Paz and Marc'Aurelio Ranzato.
\newblock {Gradient Episodic Memory for Continual Learning}.
\newblock arXiv:1706.08840v6, 2017.
\newblock URL \url{https://arxiv.org/abs/1706.08840v6}.

\bibitem[Marshall et~al.(2010)Marshall, Olkin, and Arnold]{moa}
Albert~W. Marshall, Ingram Olkin, and Barry~C. Arnold.
\newblock {Schur-Convex Functions}.
\newblock In \emph{{Inequalities: Theory of Majorization and Its
  Applications}}, pages 79--154. Springer, second edition, 2010.
\newblock URL
  \url{https://link.springer.com/chapter/10.1007/978-0-387-68276-1_3}.

\bibitem[O'Neill et~al.(2026)O'Neill, Kirkby, Liu, and Psenka]{oneill}
Charles O'Neill, Max Kirkby, Jonathon Liu, and Michael Psenka.
\newblock {Can a Language Model Learn Facts Continually in Its Weights?}
\newblock arXiv:2607.11020v3, 2026.
\newblock URL \url{https://arxiv.org/abs/2607.11020v3}.

\bibitem[Press et~al.(2023)Press, Zhang, Min, Schmidt, Smith, and Lewis]{press}
Ofir Press, Muru Zhang, Sewon Min, Ludwig Schmidt, Noah Smith, and Mike Lewis.
\newblock {Measuring and Narrowing the Compositionality Gap in Language
  Models}.
\newblock In \emph{Findings of the Association for Computational Linguistics:
  EMNLP 2023}, pages 5687--5711. Association for Computational Linguistics,
  2023.
\newblock \doi{10.18653/v1/2023.findings-emnlp.378}.
\newblock URL \url{https://aclanthology.org/2023.findings-emnlp.378/}.

\bibitem[Snell et~al.(2022)Snell, Klein, and Zhong]{snell}
Charlie Snell, Dan Klein, and Ruiqi Zhong.
\newblock {Learning by Distilling Context}.
\newblock arXiv:2209.15189v1, 2022.
\newblock URL \url{https://arxiv.org/abs/2209.15189v1}.

\bibitem[Surina et~al.(2026)Surina, Foster, Kirsch, and Hughes]{surina}
Anja Surina, Thomas Foster, Louis Kirsch, and Edward Hughes.
\newblock {Waiting for G{\"o}del: Do Self-Improving Agents Improve at
  Improving?}
\newblock arXiv:2612.06167, 2026.
\newblock URL \url{https://arxiv.org/abs/2612.06167}.

\bibitem[{Team OLMo} et~al.(2024){Team OLMo}, Walsh, Soldaini, Groeneveld, Lo,
  Arora, Bhagia, Gu, Huang, Jordan, Lambert, Schwenk, Tafjord, Anderson,
  Atkinson, Brahman, Clark, Dasigi, Dziri, Ettinger, Guerquin, Heineman,
  Ivison, Koh, Liu, Malik, Merrill, Miranda, Morrison, Murray, Nam, Poznanski,
  Pyatkin, Rangapur, Schmitz, Skjonsberg, Wadden, Wilhelm, Wilson, Zettlemoyer,
  Farhadi, Smith, and Hajishirzi]{olmo}
{Team OLMo}, Pete Walsh, Luca Soldaini, Dirk Groeneveld, Kyle Lo, Shane Arora,
  Akshita Bhagia, Yuling Gu, Shengyi Huang, Matt Jordan, Nathan Lambert, Dustin
  Schwenk, Oyvind Tafjord, Taira Anderson, David Atkinson, Faeze Brahman,
  Christopher Clark, Pradeep Dasigi, Nouha Dziri, Allyson Ettinger, Michal
  Guerquin, David Heineman, Hamish Ivison, Pang~Wei Koh, Jiacheng Liu, Saumya
  Malik, William Merrill, Lester James~V. Miranda, Jacob Morrison, Tyler
  Murray, Crystal Nam, Jake Poznanski, Valentina Pyatkin, Aman Rangapur,
  Michael Schmitz, Sam Skjonsberg, David Wadden, Christopher Wilhelm, Michael
  Wilson, Luke Zettlemoyer, Ali Farhadi, Noah~A. Smith, and Hannaneh
  Hajishirzi.
\newblock {2 OLMo 2 Furious}.
\newblock arXiv:2501.00656v3, 2024.
\newblock URL \url{https://arxiv.org/abs/2501.00656v3}.

\bibitem[Wang et~al.(2022)Wang, Wei, Schuurmans, Le, Chi, Narang, Chowdhery,
  and Zhou]{wang}
Xuezhi Wang, Jason Wei, Dale Schuurmans, Quoc Le, Ed~Chi, Sharan Narang,
  Aakanksha Chowdhery, and Denny Zhou.
\newblock {Self-Consistency Improves Chain of Thought Reasoning in Language
  Models}.
\newblock arXiv:2203.11171v4, 2022.
\newblock URL \url{https://arxiv.org/abs/2203.11171v4}.

\bibitem[Xia et~al.(2024)Xia, Malladi, Gururangan, Arora, and Chen]{less}
Mengzhou Xia, Sadhika Malladi, Suchin Gururangan, Sanjeev Arora, and Danqi
  Chen.
\newblock {LESS: Selecting Influential Data for Targeted Instruction Tuning}.
\newblock arXiv:2402.04333v3, 2024.
\newblock URL \url{https://arxiv.org/abs/2402.04333v3}.

\bibitem[Yang et~al.(2025)Yang, Li, Yang, Zhang, Hui, Zheng, Yu, Gao, Huang,
  Lv, Zheng, Liu, Zhou, Huang, Hu, Ge, Wei, Lin, Tang, Yang, Tu, Zhang, Yang,
  Yang, Zhou, Zhou, Lin, Dang, Bao, Yang, Yu, Deng, Li, Xue, Li, Zhang, Wang,
  Zhu, Men, Gao, Liu, Luo, Li, Tang, Yin, Ren, Wang, Zhang, Ren, Fan, Su,
  Zhang, Zhang, Wan, Liu, Wang, Cui, Zhang, Zhou, and Qiu]{qwen}
An~Yang, Anfeng Li, Baosong Yang, Beichen Zhang, Binyuan Hui, Bo~Zheng, Bowen
  Yu, Chang Gao, Chengen Huang, Chenxu Lv, Chujie Zheng, Dayiheng Liu, Fan
  Zhou, Fei Huang, Feng Hu, Hao Ge, Haoran Wei, Huan Lin, Jialong Tang, Jian
  Yang, Jianhong Tu, Jianwei Zhang, Jianxin Yang, Jiaxi Yang, Jing Zhou,
  Jingren Zhou, Junyang Lin, Kai Dang, Keqin Bao, Kexin Yang, Le~Yu, Lianghao
  Deng, Mei Li, Mingfeng Xue, Mingze Li, Pei Zhang, Peng Wang, Qin Zhu, Rui
  Men, Ruize Gao, Shixuan Liu, Shuang Luo, Tianhao Li, Tianyi Tang, Wenbiao
  Yin, Xingzhang Ren, Xinyu Wang, Xinyu Zhang, Xuancheng Ren, Yang Fan, Yang
  Su, Yichang Zhang, Yinger Zhang, Yu~Wan, Yuqiong Liu, Zekun Wang, Zeyu Cui,
  Zhenru Zhang, Zhipeng Zhou, and Zihan Qiu.
\newblock {Qwen3 Technical Report}.
\newblock arXiv:2505.09388v1, 2025.
\newblock URL \url{https://arxiv.org/abs/2505.09388v1}.

\bibitem[Yang et~al.(2018)Yang, Qi, Zhang, Bengio, Cohen, Salakhutdinov, and
  Manning]{hot}
Zhilin Yang, Peng Qi, Saizheng Zhang, Yoshua Bengio, William~W. Cohen, Ruslan
  Salakhutdinov, and Christopher~D. Manning.
\newblock {HotpotQA: A Dataset for Diverse, Explainable Multi-hop Question
  Answering}.
\newblock arXiv:1809.09600v1, 2018.
\newblock URL \url{https://arxiv.org/abs/1809.09600v1}.

\bibitem[Zelikman et~al.(2022)Zelikman, Wu, Mu, and Goodman]{star}
Eric Zelikman, Yuhuai Wu, Jesse Mu, and Noah~D. Goodman.
\newblock {STaR: Bootstrapping Reasoning With Reasoning}.
\newblock arXiv:2203.14465v2, 2022.
\newblock URL \url{https://arxiv.org/abs/2203.14465v2}.

\bibitem[Zhang et~al.(2026)Zhang, Tang, Long, Tang, and Luo]{wrong}
Lizhuo Zhang, Mengmeng Tang, Chenfeng Long, Xiaoyong Tang, and Xiang Luo.
\newblock {Decomposing Wrong-Consensus Agreement in LLM Self-Consistency}.
\newblock arXiv:2608.18795v2, 2026.
\newblock URL \url{https://arxiv.org/abs/2608.18795v2}.

\bibitem[Zhu et~al.(2021)Zhu, Lei, Huang, Wang, Zhang, Lv, Feng, and Chua]{tat}
Fengbin Zhu, Wenqiang Lei, Youcheng Huang, Chao Wang, Shuo Zhang, Jiancheng Lv,
  Fuli Feng, and Tat-Seng Chua.
\newblock {TAT-QA: A Question Answering Benchmark on a Hybrid of Tabular and
  Textual Content in Finance}.
\newblock arXiv:2105.07624v2, 2021.
\newblock URL \url{https://arxiv.org/abs/2105.07624v2}.

\bibitem[Zweiger et~al.(2025)Zweiger, Pari, Guo, Akyürek, Kim, and
  Agrawal]{seal}
Adam Zweiger, Jyothish Pari, Han Guo, Ekin Akyürek, Yoon Kim, and Pulkit
  Agrawal.
\newblock {Self-Adapting Language Models}.
\newblock arXiv:2506.10943v2, 2025.
\newblock URL \url{https://arxiv.org/abs/2506.10943v2}.

\end{thebibliography}
\end{document}